\documentclass[journal]{IEEEtran}
\usepackage{amsmath,amsfonts,amssymb}
\usepackage[ruled, vlined, linesnumbered]{algorithm2e}
\usepackage{array}
\usepackage[caption=false,font=normalsize,labelfont=sf,textfont=sf]{subfig}
\usepackage{textcomp}
\usepackage{stfloats}
\usepackage{url}
\usepackage{verbatim}
\usepackage{graphicx}
\usepackage{makecell}
\usepackage{booktabs}
\usepackage{multirow}   
\usepackage{cite}
\usepackage{bm}
\usepackage{enumitem}
\usepackage{tabularx}
\usepackage{amsthm}
\usepackage[switch]{lineno}
\usepackage{bbm}
\usepackage{diagbox}
\usepackage{xcolor}

\usepackage[colorlinks=true, linkcolor=blue, citecolor=blue, urlcolor=blue]{hyperref}

\newtheorem{theorem}{Theorem}
\newtheorem{definition}{Definition}

\newcommand{\mrc}[2]{\multirowcell{#1}{#2}}
\newcommand{\Genotype}{g}        
\newcommand{\Archive}{\mathcal{X}}

\SetCommentSty{mycommfont}                           
\SetKwComment{tcc}{//}{}                           

\begin{document}
\title{
Optimality-Aware Evolutionary Generator \\ for Integer Linear Programming}

\author{Ning Li, Angi Li, Yan Liu, Congying Han, Wenzhao Liu, Tiande Guo%
\thanks{N. Li is with the School of Advanced Interdisciplinary Sciences, University of Chinese Academy of Sciences, Beijing 100049, China (e-mail: lining222@mails.ucas.ac.cn).}
\thanks{A. Li is with the School of Mathematical Sciences, Nankai University, Tianjin 300191, China (e-mail: anqili@nankai.edu.cn).}
\thanks{Y. Liu is with the School of Statistics and Data Science, Nankai University, Tianjin 300191, China (e-mails: liuyan23@nankai.edu.cn).}
\thanks{W. Liu, C. Han and T. Guo are with the School of Mathematical Sciences, University of Chinese Academy of Sciences, Beijing 100049, China (e-mail: liuwenzhao22@mails.ucas.ac.cn; hancy@ucas.ac.cn; tdguo@ucas.ac.cn).}
\thanks{Yan Liu and Congying Han are the corresponding authors 
(e-mail: liuyan23@nankai.edu.cn; hancy@ucas.ac.cn).}}
\markboth{Journal of \LaTeX\ Class Files,~Vol.~14, No.~8, December~2025}%
{Shell \MakeLowercase{\textit{et al.}}: A Sample Article Using IEEEtran.cls for IEEE Journals}

\maketitle

\begin{abstract}
Deep learning methods have shown promising results in solving integer linear programming (ILP) problems. However, the widespread adoption of these data-driven methods critically depends on the availability of labeled data. Existing approaches for obtaining such data typically rely on a ``generate-then-solve" pipeline, whose computational cost becomes prohibitive as problem size increases.
To address this issue, we propose OAEG-ILP, an optimality-aware evolutionary generator that jointly produces ILP instances and high-quality candidate solutions by incorporating solution optimality into the generation process.
Specifically, OAEG-ILP first constructs initial instance-label pairs from totally unimodular constraints, and then evolves the instances using two customized mutation operators, namely rotation and translation. The rotation operator tightens the feasible region and enriches the constraint structure, while the translation operator shifts these constraints to adjust instance difficulty. 
We establish theoretical guarantees for label optimality under strict conditions. Empirical and heuristic strategies further improve generation efficiency by replacing per-instance guarantees with empirically high optimality-preservation rates.
Through instantiations for Block-Structured Integer Programming and the Maximum Independent Set problem, OAEG-ILP shows competitive performance across multiple evaluation dimensions, supporting its effectiveness and practical utility. Experiments on MIPLIB instances additionally support its extensibility to general-purpose ILPs. However, OAEG-ILP does not yet support automated operator design for broader problem classes, which will be a focus of future work.
\end{abstract}


\section{Introduction}\label{intro}
\IEEEPARstart{I}{nteger} Linear Programming (ILP) is a foundational and highly expressive framework in combinatorial optimization. It is widely recognized for its ability to model a broad range of complex decision-making problems under constraints. In particular, ILP can formulate many representative NP-hard problems, including Boolean satisfiability \cite{boolean_sat} and the Maximum Independent Set (MIS) \cite{karp1972reducibility}. It is also well-suited for addressing industrial challenges with heterogeneous instances collected in the MIPLIB benchmark library \cite{MIPLIB}. These industrial models exhibit coupled block structures, with subsystems linked by shared constraints or variables, giving rise to Block-Structured Integer Programming (BSIP) \cite{liu2024milpstudio,vanderbeck:BSIP}.

Exact algorithms, which are designed to efficiently explore exponentially large search spaces, have played a central role in ILP. As the most widely used framework among these methods, branch-and-bound \cite{land1960automatic} recursively partitions the solution space into smaller subproblems and prunes branches that cannot contain an optimal solution. Cutting planes further enhance this process by adding valid inequalities that tighten the linear programming relaxation and yield stronger bounds for pruning \cite{gomory1958outline}. Although these methods have achieved considerable success, many problems still remain challenging, which has sparked a new wave of research aimed at integrating machine learning to enhance these classical solvers \cite{bengio2021machine,han2023a,lightevoopt,liu2025apollo}.


Alongside continued algorithmic innovation, research on ILP instance generation and dataset construction has received increasing attention \cite{li_generating_2024,bowly_generation_2020,geng2023a}. High-quality data are essential for both classical solvers and learning-based methods. For classical solvers, diverse and challenging instance sets provide an empirical basis for rigorous evaluation and for identifying algorithmic weaknesses \cite{MIPLIB}. In machine learning settings, the demand for high-quality data is more pronounced, as their performance depends fundamentally on large-scale, structurally representative datasets that are labeled with ground-truth optimal solutions \cite{han2023a,lightevoopt}. However, public ILP datasets that meet these requirements remain scarce, which has become a major bottleneck. This scarcity is further aggravated by limited instance diversity and the high cost of obtaining optimal labels, thereby slowing progress in ILP research more broadly.
\IEEEpubidadjcol

To alleviate the data bottleneck and accommodate the growing demand for data, various instance generation techniques have emerged over time. 
One popular approach is to leverage domain knowledge to construct highly structured instances for specific problems, such as the Traveling Salesman Problem \cite{reinelt1991tsplib} and Set Cover \cite{balaset1998set}. Another common method relies on statistical and perturbation-based techniques, where new instances are generated either by sampling from a distribution or by modifying existing benchmarks \cite{bowly_generation_2020,li_generating_2024}. Recently, learning-based generative models have emerged in this area, where they follow a ``mask-and-replace” strategy and are trained on a set of real-world instances in order to generate new, similar instances \cite{geng2023a,acm,liu2024milpstudio}.

However, these methods suffer from three major limitations.
First, most existing generation methods focus only on instance construction and ignore the simultaneous generation of optimal labels \cite{geng2023a,acm,liu2024milpstudio,bowly_generation_2020}. This ``generate-then-solve" workflow is computationally expensive and thus hinders the efficient generation of large-scale datasets.
Second, downstream supervised learning depends on both label quality and dataset scale \cite{han2023a,liu2025apollo}. For difficult instances, optimal labels may not be certified within practical time limits. This reduces the usable training set or introduces low-quality labels, thereby limiting downstream performance.
Third, many of these techniques, particularly those based on random sampling, fail to capture the rich and heterogeneous block structures that are intrinsic to real-world problems \cite{bowly_generation_2020,geng2023a,acm}. As a result, a substantial generalization gap remains, and machine learning models trained on such synthetic data often perform poorly in practical applications.



To circumvent these limitations, we propose OAEG-ILP, a ``generate-with-label'' evolutionary framework. It replaces the conventional ``generate-then-solve'' workflow by jointly constructing ILP instances and solution labels with a high optimality-preservation rate (OPR), defined as the proportion of generated instances for which the label is certified as globally optimal.
This joint generation process combines TU initialization and specialized mutation operators within Deep MAP-Elites \cite{mouret2015Q-D} to construct a diverse archive spanning different structural and difficulty regimes.
We establish its formal properties through theoretical analysis and validate its effectiveness and practical utility through extensive experiments. These results are obtained using problem-specific mutation operators, while automating their design for broader ILP classes remains future work.

The main contributions can be summarized as follows:
\begin{enumerate}
    \item We propose OAEG-ILP, a novel framework that recasts generation as a ``generate-with-label'' process. To the best of our knowledge, OAEG-ILP is the first instance-generation method for ILP that directly incorporates optimality into the generation process. This integration enables the simultaneous generation of diverse ILP instances and their high-quality solution labels.
    
    \item We develop a suite of optimality-aware mechanisms for controlled instance evolution. TU initialization constructs an initial population with anchored labels. Subsequently, rotation diversifies the constraint structures, while translation adjusts computational difficulty. These mechanisms are designed for binary and general integer programming, as instantiated for MIS and BSIP.
    \item We characterize the representational capacity of OAEG-ILP and establish theoretical guarantees for label optimality. Empirical and heuristic strategies enable polynomial-time generation by replacing per-instance guarantees with a high optimality-preservation rate.
    \item The experiments show that OAEG-ILP generates high-quality candidate solutions while achieving competitive distribution similarity with baseline generators. Beyond these problem-specific comparisons, its applicability is evaluated on 32 heterogeneous MIPLIB cases. Finally, downstream experiments demonstrate both its advantage in label-acquisition efficiency and the resulting improvement in solver performance.
\end{enumerate}

The remainder of this paper is structured as follows. In Section \ref{Pre}, we introduce preliminary concepts. Section \ref{Method} presents our generation framework. 
Section~\ref{exam} provides instantiations of our framework for specific problems, followed by the experimental evaluation in Section~\ref{exp}. Section~\ref{sec: limit} discusses the limitations and scope, and Section~\ref{conclu}
concludes the paper.


Throughout the paper, bold symbols denote vectors or matrices, while $\mathbb{Z}$ and $\mathbb{R}$ denote the integers and real numbers, respectively. In the generation pipeline, $\bm{x}^*$ denotes the optimal solution of the initial TU instance and serves as the anchored label for subsequent operations. The notation $[\bm v]^+$ denotes the component-wise positive part of a vector, and $\|\cdot\|_1$ and $\|\cdot\|_\infty$ denote the standard norms. Table~\ref{tab:parameter_settings} summarizes recurring notation. Problem-specific parameter ranges are given in Section~\ref{exp}.

\begin{table}
\centering
\caption{Summary of notation used in OAEG-ILP}
\label{tab:parameter_settings}
\resizebox{\linewidth}{!}{
\begin{tabular}{clcl}
\toprule
$\bm{x},\bm{y}$ & Integer/dual solution & $\bm{c}$ & Objective coefficient \\
$\bm{A}$ & Constraint matrix & $\bm{b}$ & Right-hand-side (RHS)  \\
$\bm{\sigma}$ & Rotation parameter & $\gamma$ & Translation parameter \\
$\bm{R}$ & Rotation matrix & $\bm{\Delta}$ & Translation vector \\
$\mathcal{G}$ & Genotype space & $\mathcal{B}$ & Behavioral space  \\
$f$ & Quality function & $\bm \phi$ & Behavioral descriptor  \\
$\mathcal Z$ & Archive-cell index set & $\mathcal{X}$ & Deep archive \\
$\mathcal{C}$ & Problem class & $p(\cdot|\bm{\sigma})$ & Translation distribution \\
$\mathcal{U}(\cdot)$ & Continuous uniform & $\mathcal{U}\{\cdot\}$ & Discrete uniform \\
$\rho$ & Masked-pool ratio & $\mathcal{M}$ & Masked-variable pool in MIS \\
\multicolumn{4}{l}{
\begin{tabular}{@{}l@{\hspace{1.5em}}l@{}}
$n,m$ & Number of constraints and variables  \\
$\mathcal{I}_{\rm act},\mathcal{I}_{\rm inact}$
&
Index sets of active and inactive constraints
\\
$\mathcal{D}_{\bm{b}}, \mathcal{D}_{\bm{c}}$ & Distribution of the RHS and objective coefficients \\
$\Theta_{\bm{\sigma}},\Theta_{\gamma}$
& Rotation and translation parameter spaces \\
$\Theta_{\rho}$
& Masked-pool parameter spaces in MIS\\
$\sigma_{\rm s}, \sigma_{\rm blk} $ & Sparsity and block number of $\bm{R}$ in BSIP \\
$\sigma_{\rm d},\sigma_{\mathcal{D}}$ & Density and topological distribution of $\bm{R}$ in MIS \\
$\gamma_{\rm max},\gamma_{\rm emp}, \gamma_{\rm heur}$ &Translation scales for the three modes  \\
$q_i^{\rm in},q_i^{\rm out},q_i^{\rm free}$
&
LP-relaxation metrics used by heuristic translation
\\
\end{tabular}
}
\\
\bottomrule
\end{tabular}}
\end{table}

\section{Preliminaries and Related work}\label{Pre}
\subsection{Integer Linear Programming and Polyhedron}
We restrict our discussion to maximization problems in this paper. The standard form is:
\begin{equation}\label{integer form}
\begin{aligned}
&\max \ \bm{c}^\top \bm{x} \
&\text{s.t.} \ \bm{A} \bm{x} \leq \bm{b}, 
& \quad \bm{x} \in \mathbb{Z}^m,
\end{aligned}
\end{equation}
where $\bm{A}\in \mathbb{R}^{n\times m}$ is an $n \times m$ constraint matrix, $\bm{b} \in \mathbb{R}^n$ is an $n$-dimensional right-hand side (RHS) vector, and $\bm{c} \in \mathbb{R}^m$ defines the linear objective function. The core challenge arises from the integrality constraint $\bm{x} \in \mathbb{Z}^m$, which requires all decision variables to be integer values.

The constraints $\bm{A} \bm{x} \leq \bm{b}$ define a polyhedron $\mathcal{P} = \{ \bm{x} \in \mathbb{R}^m \mid \bm{A} \bm{x} \leq \bm{b} \}$, which represents the feasible region of the Linear Programming (LP) relaxation of the ILP. The actual feasible region for the ILP is the set of integer points within this polyhedron, $\bar{\mathcal{P}} = \mathcal{P} \cap \mathbb{Z}^m$. 
Let $\mathcal{P}_I$ denote the convex hull of feasible integer points, that is, $\mathcal{P}_I = \text{conv}(\bar{\mathcal{P}}) = \text{conv}(\mathcal{P} \cap \mathbb{Z}^m)$. Then $\mathcal{P}_I$ is a polyhedron and $\mathcal{P}_I \subseteq \mathcal{P}$.
The polyhedron $\mathcal{P}$ is called an integral polyhedron if all its vertices (extreme points) are integer vectors. Equivalently, $\mathcal{P}$ is integral if and only if $\mathcal{P} = \mathcal{P}_I$.


\subsection{Total Unimodularity (TU)}
Total Unimodularity is a key concept underlying integral polyhedra, whose definition is given below.
\begin{definition}[Total Unimodularity \cite{nemhauser1999integer}]
A matrix $\bm{A}$ is totally unimodular if for every square submatrix $\bm{B}$ of $\bm{A}$, it satisfies $ \textup{det}(\bm{B}) \in \{-1,0,1\}$.
\end{definition}

The significance of TU matrices in integer programming stems from their direct connection to integral polyhedra, as stated by the following well-known theorem \cite{nemhauser1999integer}.

\begin{theorem}\label{TUM and integer}
Matrix $\bm{A}$ is totally unimodular if and only if for all integer vectors $\bm{a},\bm{b},\bm{c},\bm{d}$, the vertices of the polyhedron $\{ \bm{x} \mid \bm{a} \leq \bm{x} \leq \bm{b}, \bm{c}\leq \bm{A} \bm{x} \leq \bm{d} \}$ are integer points. 
\end{theorem}

Theorem \ref{TUM and integer} establishes that if the constraint matrix $\bm{A}$ is TU and the RHS $\bm{b}$ is integral, then the feasible polyhedron $\mathcal{P}=\{\bm x\in\mathbb{R}^{m}\mid \bm Ax\le \bm b\}$ is integral ($\mathcal{P}=\mathcal{P}_I$). This enables us to obtain an optimal solution label $\bm{x}^*$ via an efficient linear programming relaxation, which is essential to our approach for generating initial instances with known optima. 

Seymour's Decomposition Theorem \cite{seymour_decomposition_1980} demonstrates that any TU matrix can be constructively derived from two fundamental types of matrices—network matrices and two specific exceptional $5\times5$ matrices—by applying a defined set of operations. These operations include standard matrix manipulations (such as row/column permutations, transposition, specific row/column additions/deletions, and pivoting) and three specific matrix sum operations ($\oplus_1, \oplus_2, \oplus_3$). This constructive principle is formally summarized as follows:

\begin{theorem}[Seymour's decomposition theorem \cite{seymour_decomposition_1980}]\label{decomposition thm}
A matrix $\bm{A}$ is totally unimodular if and only if $\bm{A}$ arises from network matrices and the two exceptional $5 \times 5$ matrices by applying the aforementioned TU-preserving operations (including permutations, transposition, specific additions/deletions, pivoting, and $\oplus_i$ sums, $i \in \{1,2,3\}$).
\end{theorem}

This theorem provides a constructive foundation for generating the initial population. It guarantees that matrices assembled from the specified building blocks and TU-preserving operations remain totally unimodular. Section~\ref{step1} develops the corresponding initialization procedure.


\subsection{Quality-Diversity and MAP-Elites}
Unlike traditional optimization, which seeks a single global optimum, Quality-Diversity (QD) \cite{pugh2016quality} aims to construct a diverse archive that covers the feature space with high-performing solutions. Formally, a QD optimization problem is defined by the tuple $\langle \mathcal{G}, \mathcal{B}, f, \bm{\phi} \rangle$ \cite{mouret2015Q-D}, where $\mathcal{G}$ denotes the search space (genotype) of candidate solutions, and $\mathcal{B}$ represents the behavioral space (feature space). The mapping is governed by a quality function $f: \mathcal{G} \to \mathbb{R}$ that assigns a quality score to each solution, and a behavioral descriptor $\bm{\phi}: \mathcal{G} \to \mathcal{B}$ that maps a solution to its feature vector. The ultimate goal is to find an archive $\mathcal{X} \subset \mathcal{G}$ that maximizes the cumulative quality, often quantified by the QD-score: $\sum_{z \in \mathcal{Z}} \max_{g \in \mathcal{X}_{z}} f(g)$, where $\mathcal{Z}$ is a discretization of $\mathcal{B}$ and $\mathcal{X}_{z}$ is the subset of archived solutions mapping to cell $z$.

The Multi-dimensional Archive of Phenotypic Elites (MAP-Elites) \cite{mouret2015Q-D} is a specific realization of QD approach. It maintains a structured archive $\mathcal{X}$, where each cell $\mathcal{X}_z$ stores the best solution computed by the quality function for the specific behavioral niche $z$. The algorithm proceeds via a steady-state evolutionary process involving selection, variation, and evaluation. Crucially, the archive update follows a strict elitist rule: a new offspring $g'$ with behavioral descriptor $\bm{\phi}(g')$ mapping to cell $z'$ is retained if and only if the cell is empty or the offspring outperforms the incumbent.
This mechanism ensures rigorous competition within each niche, while simultaneously enabling global exploration of diverse behaviors \cite{pugh2016quality}.

\subsection{Related Work}

Existing research on ILP instance generation can be categorized into three modes based on their technical characteristics. Table~\ref{tab:augmentation_comparison} summarizes their main characteristics and compares them with OAEG-ILP.


\paragraph{Knowledge-Driven Generation} Early and foundational approaches rely on domain expertise and combinatorial insights to construct benchmark instances with carefully designed structures. Representative examples include benchmark libraries for well-studied combinatorial optimization problems, such as TSPLIB for the Traveling Salesman Problem \cite{reinelt1991tsplib} and benchmark sets for Set Covering \cite{balaset1998set}. Although these methods preserve meaningful structures and can produce challenging instances, they are often labor-intensive and difficult to generalize across problem domains.

\paragraph{Statistical-Driven Generation} Statistical generation methods construct general-purpose ILP instances by sampling coefficients, sparsity patterns, or other model components from predefined probability distributions \cite{bowly_generation_2020,li_generating_2024,liu2024milpstudio}. A representative method is Bowly \cite{bowly_generation_2020}, which samples an encoded set of structural and numerical characteristics and decodes them into optimization instances.
Compared with handcrafted construction, these methods are easier to automate and provide explicit control over macroscopic properties. Nevertheless, independently sampled coefficients often fail to reproduce the intricate dependencies and combinatorial structures. 

\paragraph{Learning-Driven Generation} With the rise of deep learning, training generative models to capture the underlying data distribution represents a novel paradigm. These methods range from statistical learning on instance feature embeddings to more complex deep generative models. A prominent approach, exemplified by G2MILP \cite{geng2023a}, employs a Variational Autoencoder \cite{kingma2013auto} within a ``mask-and-replace" framework, where the model is trained to reconstruct an instance. ACM-MILP \cite{acm} further adopts a graph-based constraint-editing mechanism. The subsequent work has refined such generators to better preserve critical properties, including feasibility and combinatorial structure \cite{liu2024milpstudio}.

\begin{table}
\centering
\caption{Comparison between OAEG-ILP and representative instance generation methods for ILP.}
\label{tab:augmentation_comparison}
\resizebox{\linewidth}{!}{
\begin{tabular}{lcccc}
\hline
\mrc{2}{Mode / Method}
& \mrc{2}{Structure \\ Preservation}
& \mrc{2}{Diversity \\ Control}
& \mrc{2}{Feasible \& \\ Bounded}
& \mrc{2}{Label \\ Generation} \\ \\
\hline
Knowledge-Driven~\cite{reinelt1991tsplib,balaset1998set}
& Yes & No & Yes & No  \\
Statistical-Driven~\cite{bowly_generation_2020,li_generating_2024}
& No & Partial & Yes & No  \\
Learning-Driven~\cite{geng2023a,acm,liu2024milpstudio}
& Partial & Partial & No & No  \\
Evolution-Driven (\textbf{OAEG-ILP})
& Yes & Yes & Yes & Yes  \\
\hline
\end{tabular}
}
\end{table}

Acquiring labeled data is a critical bottleneck for all these generation methods. Existing methods universally rely on a ``generate-then-solve'' workflow, which feeds generated instances into exact solvers (e.g., Gurobi \cite{gurobi}, SCIP \cite{achterberg2009scip}). For non-trivial ILPs, this solving phase is computationally prohibitive, often taking hours to days \cite{bengio2021machine,achterberg_mixed_2013}. Consequently, the massive overhead severely limits the scale and diversity of labeled datasets. This motivates our ``generate-with-label'' paradigm, which constructs instances together with high-quality solution labels.

\section{Methodology}
\label{Method}
In this section, we provide a detailed description of the evolutionary framework used to generate various ILP instances, along with candidate solution labels whose optimality is strictly guaranteed or empirically preserved at a high OPR. Section \ref{step1} describes the construction of the initial population, where we leverage TU matrices to ensure each ``ancestor" instance possesses a readily obtainable optimal solution label. Subsequently, Sections \ref{step2} and \ref{step3} introduce the core evolutionary operators: rotation and translation. These specifically designed mutation operators are applied to enrich the structural diversity and computational difficulty, while aiming to preserve the optimality of the anchored solution label. Last, Section \ref{step4} details our QD evolutionary framework.

\subsection{TU initialization}\label{step1}
Since the feasible region of each ILP corresponds to a unique maximal integral polyhedron contained in the feasible region \cite{nemhauser1999integer}, our generative framework starts with generating an integral polyhedron. According to Theorem \ref{TUM and integer}, any feasible region defined by a TU constraint matrix and an integer RHS vector is guaranteed to be an integral polyhedron. Thus, the task of generating an integral polyhedron can be reduced to generating a TU matrix.

\begin{figure}
    \centering
    \includegraphics[width=0.9\linewidth]{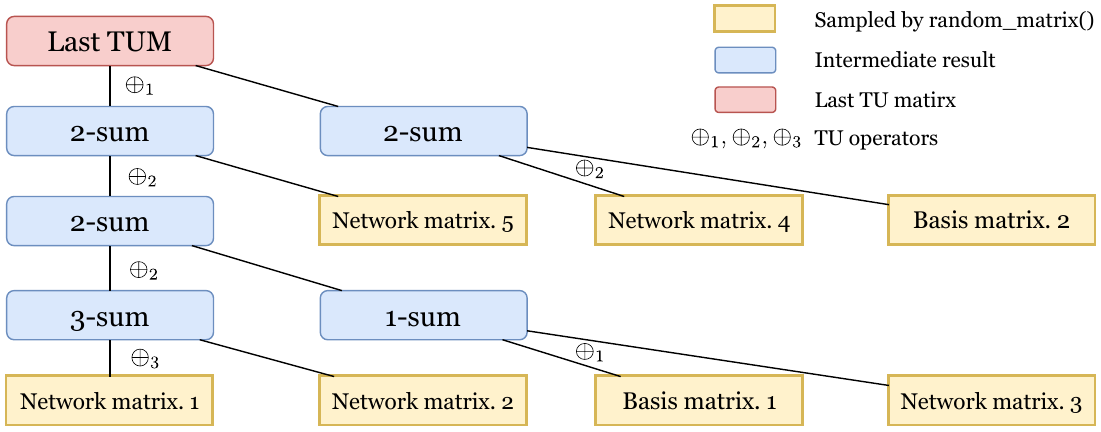}
    \caption{Constructing TU matrix following Seymour’s decomposition theorem.}
    \label{fig:TU_gen}
\end{figure}

Following Seymour’s decomposition theorem, we construct the TU matrix through a randomly generated decomposition tree. Its leaves are initialized using network or exceptional matrices, while its internal nodes apply TU-preserving operations, including $\oplus_1$, $\oplus_2$, and $\oplus_3$, pivoting, and row or column duplication. Recursively applying these operations yields the final matrix $\bm{A}_{\rm TU} \in \mathbb{Z}^{n\times m}$, denoted by $\mathtt{TU\_Generate}(n,m)$, as illustrated in Fig.~\ref{fig:TU_gen}.

This hierarchical construction produces a broad and diverse family of TU matrices, which provide diverse starting points for evolution. Next, we sample an objective function $\bm{c}\sim\mathcal{D}_{\bm{c}}$ and an integer RHS $\bm{b}\sim\mathcal{D}_{\bm{b}}$ to define the initial integer programming problem:
\begin{equation}
\begin{aligned}
\max & \ \bm{c}^\top \bm{x} \quad \text{s.t.} \
     \bm{x} \in \bar{\mathcal{P}}_{\rm TU}, \\
\bar{\mathcal{P}}_{\rm TU} :=\;\;& 
     \{\bm{x}\in\mathbb{Z}^m \mid 
       \bm{A}_{\rm TU}\bm{x}\le \bm{b},
       \bm{b}\in\mathbb{Z}^n \}.
\end{aligned}
\label{PRB.TU}
\end{equation}

According to Theorem \ref{TUM and integer}, the LP relaxation of \eqref{PRB.TU} coincides with the convex hull of $\bar{\mathcal{P}}_{\rm TU}$, guaranteeing the existence of an integral optimal extreme point. This key property allows us to efficiently determine the optimal label $\bm{x}^*$ for each ``ancestor'' instance in the initial population with a single LP call. Here, the TU structure serves solely as an initialization mechanism for obtaining anchored labels and does not constrain the structural properties of the evolved instances. During the subsequent evolutionary process, our mutation operators modify the instance genotype
$(\bm A_{\rm TU},\bm b,\bm c)$ while aiming to preserve the optimality of anchored label $\bm x^*$. 

\subsection{Constraints Rotation}\label{step2}
Although TU matrices guarantee integer-optimal solutions for any objective direction, the generation method determines their structure to be highly specific (composed of $\{-1,0,1\}$, often in a block-diagonal form). To achieve structural diversity, we apply suitable transformations to the constraints, specifically by introducing rotation operations.

Formally, applying the rotation operator to the constraint yields the following new instance:
\begin{equation}
\begin{aligned}
&\max \ \bm{c}^\top \bm{x} \quad \text{s.t.} \
     \bm{x} \in \bar{\mathcal{P}}_{rot}, \\
 \bar{\mathcal{P}}_{rot} := 
     \{\bm{x}\in&\mathbb{Z}^m \mid 
       (\bm{A}_{\rm TU}+\bm{R})\bm{x}\le \bm{b}+\bm{Rx}^*,
       \bm{b}\in\mathbb{Z}^n \}.
\end{aligned}
\label{PRB.Rotation-ILP}
\end{equation}
Here, $\bm{R}$ denotes the rotation matrix, and $\bar{\mathcal{P}}_{rot}$ represents the updated polyhedral feasible region. The construction of $\bm{R}$ is explicitly controlled by a problem-specific parameter $\bm{\sigma} \in \Theta_{\bm \sigma}$, which in some cases may be the sparsity of the constraint matrix or the characteristics of its diagonal blocks. More specifically, $\bm{\sigma}$ may also encode additional structural properties, as detailed in the case studies and Table \ref{tab:parameter_settings}.



In subproblem \eqref{PRB.TU}, we have already found an optimal solution $\bm{x}^*$. The rotation operation in \eqref{PRB.Rotation-ILP} preserves the feasibility of $\bm{x}^*$ but not its optimality. The optimal integer solution may consequently shift to another point in the solution space. To ensure that $\bm{x}^*$ remains a global optimum, additional restrictions are imposed on the simultaneous rotations.


The complementary slackness theorem \cite{linear_program} offers a crucial insight: the optimality of $\bm{x}^*$ is fundamentally linked to the existence of a corresponding dual feasible solution $\bm{y}^*$ that satisfies specific conditions. Therefore, to ensure $\bm{x}^*$ remains optimal after rotation, the rotation must be designed to preserve dual feasibility for the modified problem, specifically with respect to the constraints active at $\bm{x}^*$. 

Define the set of active constraints $\mathcal{I}_{\rm act} = \{i \mid \bm{a}_i^\top \bm{x}^*=b_i ,i=1,2,\dots,n \}$ and inactive constraints $\mathcal{I}_{\rm inact} = \{i \mid \bm{a}_i^\top \bm{x}^* < b_i ,i=1,2,\dots,n \}$. The following theorem characterizes the set of rotations which preserve the optimality of the anchored solution label $\bm{x}^*$:
\begin{theorem}\label{th:rotation1}
Let $\bm{x}^*$ be an optimal solution to the LP relaxation of \eqref{PRB.TU}, with corresponding active and inactive constraint sets $\mathcal{I}_{\rm act}$ and $\mathcal{I}_{\rm inact}$. For any matrix $\bm{R} \in \mathbb{R}^{n \times m}$, we define the rotated problem as \eqref{PRB.Rotation-ILP}.
Let $\bm A := \bm A_{\rm TU}$, then $\bm{x}^*$ is optimal for LP relaxation of \eqref{PRB.Rotation-ILP} if and only if there exists a vector $\tilde{\bm{y}}\in \mathbb{R}^n_+$, with $\tilde{y}_i=0$ for all $i \in \mathcal{I}_{\rm inact}$, such that
\begin{equation}\label{eq:dual-feas}
    (\bm{A}_{\mathcal{I}_{\rm act}}+\bm{R}_{\mathcal{I}_{\rm act}})^\top \tilde{\bm{y}}_{\mathcal{I}_{\rm act}}= \bm{c}.
\end{equation}
(See supplementary material for the full proof.)
\end{theorem}

Instead of re-optimization of the rotated instance to verify the optimality of $\bm{x}^*$, Theorem~\ref{th:rotation1} reformulates this task as a feasibility check for a non-negative vector $\tilde{\bm{y}}$ satisfying the linear equalities in \eqref{eq:dual-feas}.
This feasibility problem involves only the active constraints. We can first fix $\tilde{\bm{y}}$ and then construct the rotation matrix to satisfy the dual-feasibility condition by design, thereby obviating the need for a feasibility check, as detailed in Section~\ref{exam}.

\begin{figure}
    \centering
    \includegraphics[width=\linewidth]{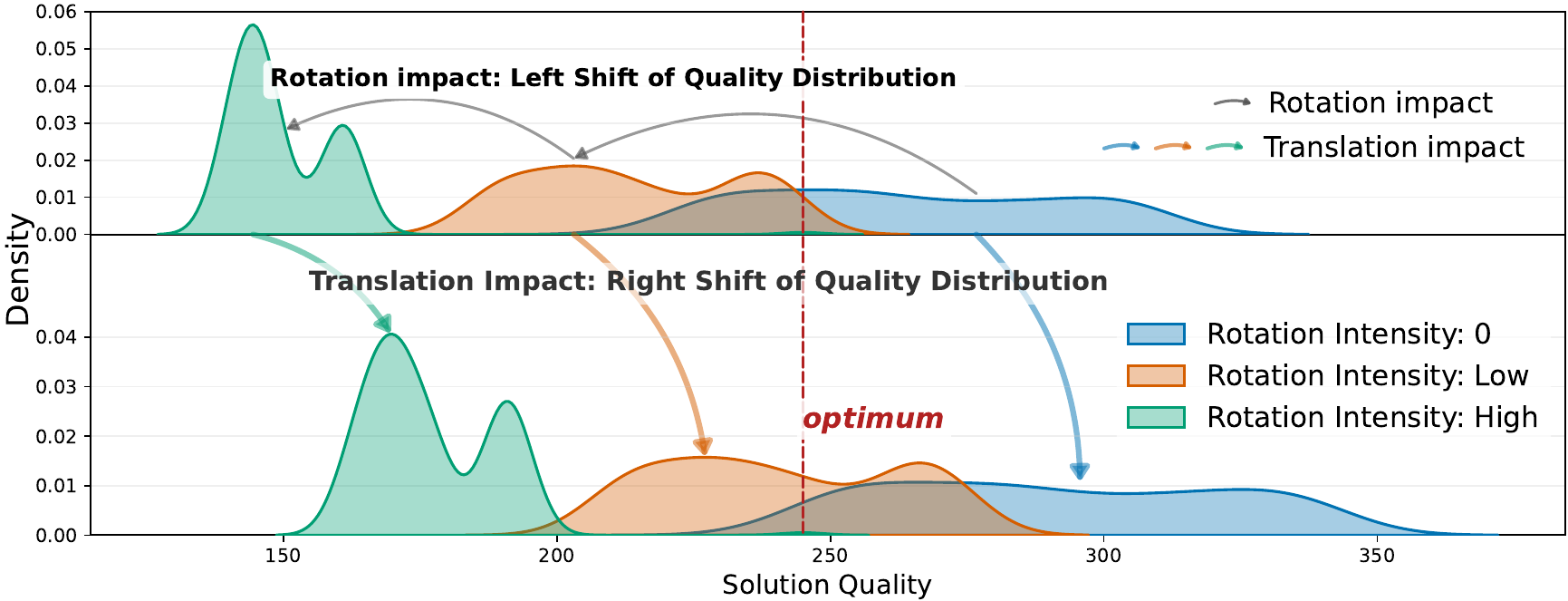}
    \caption{Density distributions of the penalized solution-quality scores across different generation stages. Increasing the rotation intensity shifts alternative solutions toward lower-quality regions, whereas the planted optimum $\bm{x}^*$ remains unchanged, as indicated by the red dashed line.}
    \label{fig:energy_fun}
\end{figure}

The rotation operator also tightens the feasible region. In Fig.~\ref{fig:energy_fun}, we randomly sample candidate solutions $\{\bm{x}^*, \bm{x}_1, \bm{x}_2, \dots\}$ and evaluate their quality using the penalized score
$\bm{c}^\top \bm{x} - \lambda \|[\bm{A}'\bm{x}-\bm{b}']^+\|_1$.
It shows that increasing the rotation intensity shifts the quality distribution of alternative solutions to the left while preserving the quality of the planted optimum $\bm{x}^*$. This enlarged quality gap provides additional tolerance, allowing the generator to explore harder instances while making label optimality more robust to perturbation.

\subsection{Constraints Translation}\label{step3}
The first two steps generate instances that satisfy the desired constraint structure while strictly preserving the optimality of the anchored label $\bm{x}^*$. However, these instances are still computationally inadequate because the integer solution can be solved by an LP call. To span a broad range of difficulty, we conclude the generation procedure by applying a translation operation that perturbs the RHS with a translation vector $\bm{\Delta}$, thereby generating a new instance: 
\begin{equation}
\begin{aligned}
&\max \ \bm{c}^\top \bm{x} \quad \text{s.t.} \
     \bm{x} \in \bar{\mathcal{P}}_{\rm trans}, \\
 \bar{\mathcal{P}}_{\rm trans} &:=\;\; 
     \{\bm{x}\in\mathbb{Z}^m \mid 
       \bm{A}'\bm{x}\le \bm{b}'+\bm{\Delta} \}.
\end{aligned}
\label{PRB.Trans-ILP}
\end{equation}
Here, $\bm{A}' = \bm{A}_{\rm TU} + \bm{R}$ and $\bm{b}' = \bm{b} + \bm{R}\bm{x}^*$ denote the constraint matrix and the RHS vector, respectively, which are inherited from the previously rotated instance \eqref{PRB.Rotation-ILP}. 

Combining the sequential operations in \eqref{PRB.TU}, \eqref{PRB.Rotation-ILP}, and \eqref{PRB.Trans-ILP}, we establish the representational capacity of OAEG-ILP. 
\begin{theorem}[Representational Capacity]
    For any valid ILP instance $(\bm{A}^{\rm tar}, \bm{b}^{\rm tar}, \bm{c})$ with optimum $\bm{x}^*$, there exists a TU matrix $\bm{A}_{\rm TU}$, a rotation matrix $\bm{R}$ satisfying \eqref{eq:dual-feas}, and a translation vector $\bm{\Delta}$ such that it can be exactly reconstructed as $\bm{A}^{\rm tar} = \bm{A}_{\rm TU} + \bm{R}$ and $\bm{b}^{\rm tar} = \bm{A}_{\rm TU}\bm{x}^* + \bm{R}\bm{x}^* + \bm{\Delta}$.    
\label{thm:representational_capacity}
\end{theorem}



Theorem \ref{thm:representational_capacity} shows that any target ILP can be existentially reconstructed from one of its optimal solutions through TU initialization, rotation, and translation. The proof is provided in the supplementary material. 

In practical generation, once $\bm{A}_{\rm TU}$ and $\bm{R}$ have been determined based on the desired instance structure, the translation vector $\bm \Delta$ should be sampled. 
Accordingly, we provide an exact translation that theoretically guarantees label optimality, which applies a uniform perturbation under the maximum safe translation boundary:
\begin{align}
        \bm{\Delta}_{\rm exact} &\sim \mathcal{U}(0, \gamma_{\rm max})^n, \label{eq:exact} \\
        \text{where }\gamma_{\rm max} = \min&_{\substack{\bm{z}\in \mathbb{Z}^m , \bm{c}^\top \bm{z}>0}} \| [\bm{A}'(\bm{x}^*+\bm{z}) - \bm{b}']^+ \|_{\infty}. \label{eq:tans_scale}
\end{align}
The vector
$\left[\bm{A}'(\bm{x}^*+\bm{z})-\bm{b}'\right]^+$
measures its component-wise constraint violations before translation. The value $\gamma_{\rm max}$ denotes the smallest translation boundary at which an improving integer solution may become feasible. For any $\|\bm{\Delta}\|_\infty<\gamma_{\rm max}$, the anchor label $\bm{x}^*$ remains globally optimal after translation.

The sequential pipeline established so far (e.g., TU initialization, constraint rotation, and the exact translation) theoretically guarantees the optimality of the anchored label $\bm{x}^*$.
For large-scale dataset generation, computing $\gamma_{\rm max}$ incurs $\mathcal{O}(2^m)$ worst-case cost.
We therefore introduce two alternatives, as summarized in Table~\ref{tab:translation_comparison}. These translations relax theoretical label-optimality to high OPR in exchange for polynomial-time implementation. In practice, the empirical and heuristic translations serve as the primary modes.

\begin{table}
    \centering
    \caption{Comparison of the Three Translations.}
    \label{tab:translation_comparison}
    \renewcommand{\arraystretch}{1.5} 
    
    \begin{tabular}{
        |>{\centering\arraybackslash}m{0.15\linewidth}
        |>{\centering\arraybackslash}m{0.31\linewidth}
        |>{\centering\arraybackslash}m{0.15\linewidth}
        |>{\centering\arraybackslash}m{0.17\linewidth}|
    }
        \hline
        \textbf{Translation} & \textbf{Core Mechanism} & \textbf{Generation Cost} & \textbf{Label Optimality} \\ 
        \hline
        
        \textbf{Exact ($\bm{\Delta}_{\rm exact}$)} & Computes minimum constraint shift via \eqref{eq:tans_scale} & $\mathcal{O}(2^m)$ & Theoretically guaranteed \\ \hline
        
        \textbf{Empirical ($\bm{\Delta}_{\rm emp}$)} & Data-driven calibration via evolutionary history & $\mathcal{O}(n)$ & Assessed by OPR \\ \hline
        
        \textbf{Heuristic ($\bm{\Delta}_{\rm heur}$)} & Dual-guided asymmetric translation & \scalebox{0.75}{$\mathcal{O}(\text{poly}(n, \allowbreak m))$} & Assessed by OPR \\ 
        \hline
    \end{tabular}
\end{table}


The empirical translation $\bm{\Delta}_{\rm emp}$ shares the same uniform perturbation structure as the exact method, as defined below:
\begin{equation}\label{eq:empirical}
    \bm{\Delta}_{\rm emp} \sim \mathcal{U}(0, \gamma_{\rm emp})^n,    
\end{equation}
where $\gamma_{\rm emp}$ is the empirical safe threshold. Rather than being computed exactly in \eqref{eq:tans_scale}, this threshold is inferred from posterior knowledge extracted from historical generation trajectories within our evolutionary framework. Once a reliable $\gamma_{\rm emp}$ is established, the translation cost for any subsequent instance reduces to $\mathcal{O}(n)$. Therefore, the initial search cost can be amortized, and the calibrated $\gamma_{\rm emp}$ can be used to generate an effectively unbounded stream of challenging instances and their high-quality candidate labels.

\begin{figure}
\centering
\begin{minipage}[t]{0.48\linewidth}
    \includegraphics[width=1\linewidth]{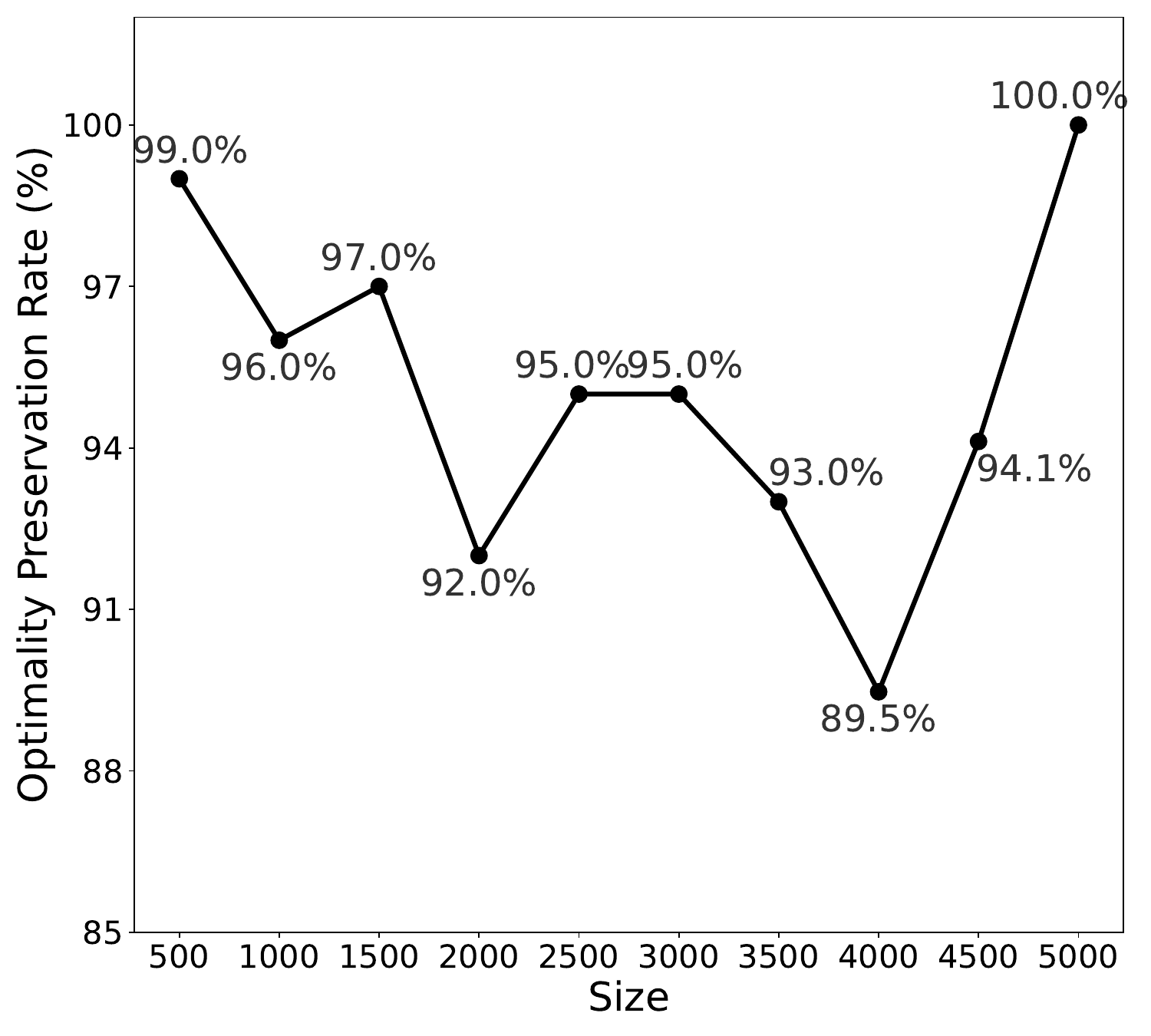}
\end{minipage}
\begin{minipage}[t]{0.48\linewidth}
\centering
    \includegraphics[width=1\linewidth]{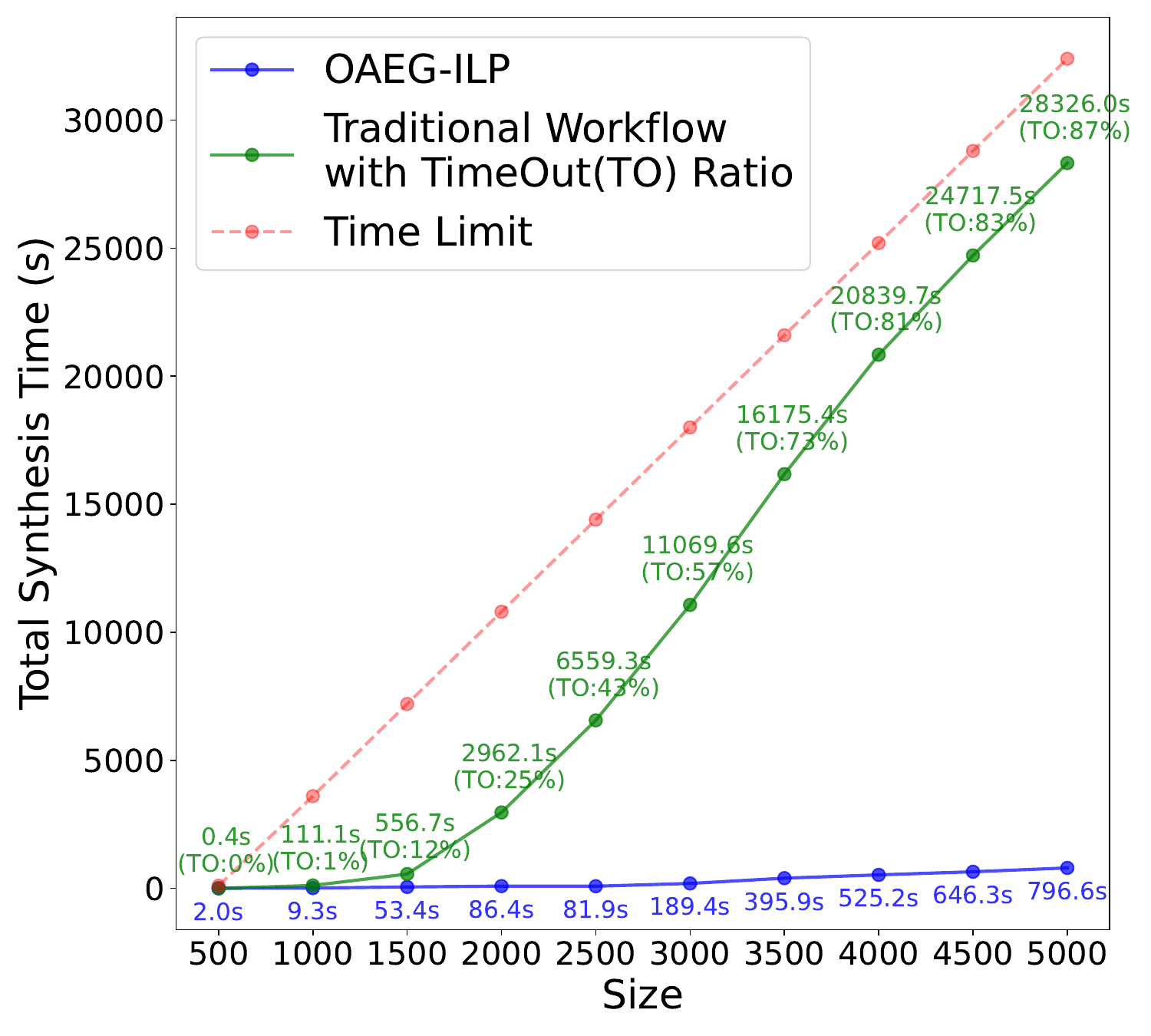}
\end{minipage}
\caption{Impact of the number of variables on OPR and Generation cost for MIS instances (detailed in Section \ref{sec:MIS}).}
\label{fig:timeandacc}
\end{figure}

The heuristic approach leverages prior knowledge extracted from the continuous LP relaxation. Let $\bm{y}^* \ge \bm{0}$ denote the optimal dual variables of the relaxed instance before translation. 
We formulate the following heuristic approach translation:
\begin{equation}\label{eq:heuristic}
(\bm{\Delta}_{\rm heur})_i \sim \mathcal{U}\left(0, \frac{\gamma_{\rm heur}}{y^*_i + \epsilon}\right), \quad \forall i \in {1, \dots, n},
\end{equation}
where $\gamma_{\rm heur}$ is a base scaling factor and $\epsilon > 0$ is a small constant to prevent division by zero. This mechanism exploits the constraint sensitivity encoded in the dual optimal solution $\bm{y}^*$. It then selectively modifies non-critical constraints with small $y^*_i$ while protecting the critical ones. Notably, this dual vector $\bm{y}^*$ can be directly assembled from the $\tilde{\bm{y}}$ verified during the rotation phase (Theorem \ref{th:rotation1}), with zeros assigned to all non-active constraints.
Even without reusing the cached dual solutions $\bm{y}^*$, this procedure remains $\mathcal{O}(\text{poly}(n, \allowbreak m))$, as it only requires solving a simple linear program. As a result, our method avoids NP-hard computations and achieves a substantial increase in generation efficiency, as shown in Fig.~\ref{fig:timeandacc}, while maintaining high robustness in optimality preservation across varying problem scales.


During stochastic evolution, the rotation parameter $\bm \sigma$ is first sampled from
$\Theta_{\bm \sigma}$. For the empirical and heuristic modes, the translation scale $\gamma_{\rm emp},\gamma_{\rm heur} \in \Theta_\gamma$ is subsequently sampled from a structure-conditioned
distribution $p(\cdot|\bm{\sigma})$,
such that each structural configuration maintains its own sampling preference
over translation scales. Initially, for each structural configuration $\bm{\sigma}$, the distribution is initialized as $p^{(0)}(\cdot|\bm{\sigma})=\mathcal{U} \{ \Theta_{\gamma}\}$. 

\subsection{Algorithmic Realization: A Quality-Diversity Perspective}\label{step4}
To construct a diverse archive of instances spanning a broad range of computational difficulty and structural characteristics, we adopt the QD approach \cite{mouret2015Q-D}.
Using two specific mutation operators together with a defined quality function, we steer the population toward targeted regions within the feature space of structure and difficulty. 

\begin{algorithm}
\caption{OAEG-ILP: Optimality-Aware Evolutionary Generator via Deep MAP-Elites}
\label{alg:opeg_framework}

\SetKwInput{KwIn}{Input}
\SetKwInput{KwOut}{Output}

\KwIn{$\mathcal{C}$: Problem class (e.g., MIS, BSIP); $T_{\rm max}$: Max iterations; $n, m$: Numbers of constraints and variables; $\mathcal{B}$: Behavioral space ($\Theta_{\bm{\sigma}}, \Theta_\gamma$)}
\KwOut{$\Archive$: Deep archive containing diverse tuples}

$\Archive_z \leftarrow \emptyset,\quad \forall z\in\mathcal Z$\;

\For{$k \leftarrow 1$ \KwTo $K$}{
    $\bm{A}^{(k)}_{\rm TU} \sim \mathtt{TU\_Generate}^{\mathcal{C}}(n,m)$\;
    Sample $\bm{b}^{(k)} \sim \mathcal{D}_{\bm{b}}^\mathcal{C}, \bm{c}^{(k)} \sim \mathcal{D}_{\bm{c}}^\mathcal{C}$\;
    Solve the optimal solution $\bm{x}^{*(k)}$ of \eqref{PRB.TU}\;
    $\Genotype^{(k)} \leftarrow (\bm{A}^{(k)}_{\rm TU}, \bm{b}^{(k)}, \bm{c}^{(k)}, \bm{x}^{*(k)},0, 0)$\;
    $\Archive_{\bm{0}} \leftarrow \Archive_{\bm{0}} \cup \{ \Genotype^{(k)} \}$\;
}

\For{$iter \leftarrow 1$ \KwTo $T_{\rm max}$}{
    $\Genotype_{parent} \sim \mathcal{U}(\mathcal{X}_0)$\;
    $(\bm{A}, \bm{b}, \bm{c}, \bm{x}^*,\cdot, \cdot) \leftarrow \Genotype_{parent}$\;
    
    Sampling rotation parameters: $\bm{\sigma} \sim \mathcal{U}(\Theta_{\bm{\sigma}}^\mathcal{C})$\;
    
    $\bm{R} \leftarrow \texttt{Rotate}(\bm{A}, \bm{b},  \bm{x}^*,\bm{\sigma}, \mathcal{C})$\;
    $\bm{A}' \leftarrow \bm{A}+\bm{R}$; $\bm{b}' \leftarrow \bm{b}+\bm{Rx}^*$ \;
    $\gamma \leftarrow 
    \begin{cases} 
      \text{Solve \eqref{eq:tans_scale} or \eqref{eq:MISdeltaexact}}, & \textit{if mode} = \textit{Exact} \\
      \text{Sample from } p(\cdot|\bm{\sigma}), & \textit{if mode} = \textit{Emp/Heur}
    \end{cases}$\;
    $\bm{\Delta} \leftarrow \texttt{Translate}(\bm{A}', \bm{b}', \bm{x}^*,\gamma, \mathcal{C})$\;
    $\Genotype_{\rm child} \leftarrow (\bm{A}', \bm{b}'+\bm{\Delta}, \bm{c}, \bm{x}^*, \bm{\sigma}, \gamma)$

    Compute the quality in \eqref{eq:quality fun}: $h \leftarrow f(g_{\rm child})$ \;

    \eIf{$h = -\infty$}{
        $p(\cdot|\bm{\sigma})
        \leftarrow
        \texttt{AdaptiveDecay}
        \bigl(
        p(\cdot|\bm{\sigma}),
        \gamma
        \bigr)$;
    }{
        $z' \leftarrow \textbf{MapDescriptor}(\bm{\sigma}, \gamma)$\;
        \eIf{$|\Archive_{z'}| < \text{BufferCapacity}$}{
            $\Archive_{z'} \leftarrow \Archive_{z'} \cup \{ (\Genotype_{\rm child},  h) \}$\;
        }{
            \If{$h > h_{\rm worst}$}{
                Replace worst elite with $(\Genotype_{\rm child}, h)$\;
            }
        }
    }
}
\Return{$\Archive$}

\end{algorithm}

Formally, we define the QD tuple $\langle \mathcal{G}, \mathcal{B}, f, \bm{\phi} \rangle$ as follows:

\subsubsection{Genotype Space (\texorpdfstring{$\mathcal{G}$}{G})}
A genotype $g \in \mathcal{G}$ encapsulates information required to construct an instance. It is defined as tuple $(\bm{A}, \bm{b}, \bm{c},\bm{x}^*,  \bm{\sigma}, \gamma)$, 
where $(\bm{A}, \bm{b}, \bm{c},\bm{x}^*)$ encode the instance state and $(\bm{\sigma}, \gamma)$ encode the evolutionary trajectory.

\subsubsection{Behavioral Space (\texorpdfstring{$\mathcal{B}$}{B})}
The behavioral descriptor $\bm{\phi}:\mathcal{G}\rightarrow\mathcal{B}$ maps each instance (genotype) $g$ to a behavioral space defined by the rotation and translation parameters:
$\bm{\phi}(g)=(\bm{\sigma},\gamma)$,
where $\bm{\sigma}\in\Theta_{\bm{\sigma}}$ and
$\gamma\in\Theta_{\gamma}$.

\subsubsection{Quality Function (\texorpdfstring{$f$}{f}) with Constraints}
The fitness of a genotype (instance) $g \in \mathcal{G}$ is defined by its wall-clock solving time $t_{\rm solve}$, subject to a strict feasibility constraint regarding optimality preservation:
\begin{equation}\label{eq:quality fun}
    f(g) = 
    \begin{cases}
    t_{\rm solve}(g), & \text{if } \bm{x}^* \text{ remains optimal}, \\
    -\infty, & \text{otherwise},
    \end{cases}
\end{equation}

\subsubsection{Deep Archive and Stochastic Evolution}
Since a single coordinate $(\bm{\sigma}, \gamma)$ in the behavioral space maps to a distribution of possible instances rather than a deterministic singleton, we extend the standard MAP-Elites archive to a deep archive \cite{pugh2016quality}, in which each cell $\mathcal{X}_z$ serves as a container that stores a buffer of distinct instances generated under the same parameter configuration.
It enables the maintenance of diversity at two levels: capturing a broad structural spectrum across different parameter settings while retaining the rich stochastic variability inherent in each specific configuration.

Driven by the Deep MAP-Elites method, we introduce OAEG-ILP, a framework that embeds the optimality of the anchored label within a QD search. 
Algorithm~\ref{alg:opeg_framework} summarizes the complete OAEG-ILP procedure. Starting from TU ancestors with known optima, OAEG-ILP applies the rotation and translation operators to generate offspring, evaluates their quality using~\eqref{eq:quality fun}, and inserts optimality-preserving instances into the corresponding deep-archive cells determined by $\bm{\phi}(g_{\rm child})$. Failed offspring trigger $\texttt{AdaptiveDecay}()$ to update the structure-conditioned distribution $p(\cdot |\bm{\sigma})$. Specifically, when \(h=f(g_{\rm child})=-\infty\), the probability associated with its translation scale \(\gamma\) is updated as
\[
p^{\mathrm{new}}(\gamma\mid\bm{\sigma})
=
\frac{
    p(\gamma\mid\bm{\sigma})
    \exp\!\left(
        -\lambda_{\rm dec}
        \mathbb{I}[\gamma=\gamma_{\rm fail}]
    \right)
}{
    \displaystyle
    \sum_{\tilde{\gamma}\in\Theta_{\gamma}}
    p(\tilde{\gamma}\mid\bm{\sigma})
    \exp\!\left(
        -\lambda_{\rm dec}
        \mathbb{I}[\tilde{\gamma}=\gamma_{\rm fail}]
    \right)
}.
\]
where $\lambda_{\rm dec}=0.1$ denotes the decay strength. This update reduces the probability of resampling the failed translation while normalizing the distribution over all scales.

\begin{table}
    \centering
    \caption{Computational Complexity Analysis of OAEG-ILP and Baselines. Here, $M_{\rm leaf}$ is the number of leaf nodes in Fig.~\ref{fig:TU_gen}; $N_{\rm train}$ and $N_{\rm calib}$ denote the numbers of training and calibration instances; $E$ is the number of training epochs; $C_{\rm Net}$ represents the cost of network computation.}
    \label{tab:complexity}
    \renewcommand{\arraystretch}{1.3} 
    \resizebox{\linewidth}{!}{ 
    \begin{tabular}{@{}lll@{}}
        \toprule
        \multicolumn{3}{c}{(a) Complexity of Core Generative Operators in OAEG-ILP} \\
        \midrule
        Operator & \multicolumn{2}{l}{Complexity} \\
        \midrule
        TU Matrix Init. & \multicolumn{2}{l}{$\mathcal{O}(mn\log M_{leaf})$ ($M_{leaf}$: number of leaf nodes in Fig.~\ref{fig:TU_gen})} \\
        Constraints Rotation & \multicolumn{2}{l}{$\mathcal{O}(mn)$} \\
        Constraints Trans. & \multicolumn{2}{l}{$\mathcal{O}(2^m)$ / $\mathcal{O}(\text{poly})$ / $\mathcal{O}(n)$ (Exact/Heur./Emp.)} \\
        
        \midrule
        \midrule
        \multicolumn{3}{c}{(b) Phase-wise Complexity Comparison} \\
        \midrule
        Method & Offline Phase (Training/Calib.) & Online Phase (Gen.)  \\ 
        \midrule
        ML-based Baselines & 
        $\mathcal{O}\big(N_{\rm train} \cdot (2^m + mn\cdot EC_{\rm Net} )\big)$ & 
        $\mathcal{O}\big(mn\cdot C_{\rm Net}
         + 2^m\big)$  \\ 
        \textbf{OAEG-ILP (Emp/heur)} & 
        $\mathcal{O}\big( N_{\rm calib} \cdot 2^m\big)$ & 
        $\mathcal{O}\big(\text{poly}(n, m)\big)$  \\ 
        \bottomrule
    \end{tabular}
    }
\end{table}



To analyze generation efficiency, we decompose the workflow into offline preparation (e.g.,neural-network training, parameter calibration) and online synthesis (instance and candidate-label generation).  For the empirical and heuristic modes, OAEG-ILP bypasses the quality-function evaluation during online synthesis. The empirical mode selects a calibrated $\gamma_{\rm emp}$ corresponding to the desired OPR, whereas the heuristic mode additionally exploits the LP-based guidance to apply a prescribed $\gamma_{\rm heur}$ across constraints. Thus, its complexity is dictated by the three generative operators, each of which exhibits at most $\mathcal{O}(\text{poly}(n, m))$ as summarized in Table \ref{tab:complexity}(a). Table \ref{tab:complexity}(b) further compares the phase-wise complexity with learning-based baselines. Our ``generate-with-label'' method removes solver-based label acquisition from the online synthesis process. The corresponding empirical efficiency results are presented in Section \ref{exp}. 

\section{Framework Instantiation}\label{exam}

We validate the effectiveness of the framework by generating challenging instances for two problem classes that differ in their integer programming formulations: BSIP \cite{liu2024milpstudio} and MIS \cite{karp1972reducibility}.
Table~\ref{tab:instantiation_correspondence} presents the correspondence between the TU initialization, rotation, and translation mechanisms and their problem-specific realizations for BSIP and MIS.

\begin{table}
\centering
\caption{Problem-Specific Instantiations for BSIP and MIS.}
\label{tab:instantiation_correspondence}
\footnotesize
\renewcommand{\arraystretch}{1.25}
\renewcommand{\tabularxcolumn}[1]{m{#1}}
\setlength{\tabcolsep}{6pt}
\begin{tabularx}{\linewidth}{
    >{\raggedright\arraybackslash}m{0.13\linewidth}
    >{\raggedright\arraybackslash}X|
    >{\raggedright\arraybackslash}X}
\toprule
\makebox[\linewidth][c]{\textbf{Component}}
&
\makebox[\linewidth][c]{\textbf{BSIP}}
&
\makebox[\linewidth][c]{\textbf{MIS}}
\\
\midrule

\makebox[\linewidth][l]{\textbf{TU Init.}}
&
$\begin{aligned}
&\bm{c}
    \sim \mathcal{U}(c_{\min},c_{\max})^m\\
&\bm{A}
    \sim \mathtt{TU\_Generate}(n,m)\\
&\bm{b}
    \sim \mathcal{U}(b_{\min},b_{\max})^n
\end{aligned}$
&
$\begin{aligned}
&\bm{c}
    = \bm{1}_m\\
&\bm{A}
    = [\bm{A}_{\rm TU}^{\top},
        \bm{I}_{\mathcal M}^{\top},\bm{I}_{\mathcal V}]^{\top}\\
&\bm{b}
    = [\bm{1}_n^{\top},
        \bm{0}_{|\mathcal M|}^{\top},\bm{1}_K^{\top}]^{\top}
\end{aligned}$ \\
\midrule

\makebox[\linewidth][l]{\textbf{Rotation}}
&
$\begin{aligned}
&\bm{R}_{-i}
\sim \mathtt{Sample}(\sigma_{\rm s},\sigma_{\rm blk})\\
&\bm{R}_{i}
=
-\tfrac{
\bm{R}_{\mathcal I_{\rm act}\setminus i}^{\top}
\bm{y}^{*}_{\mathcal I_{\rm act}\setminus i}
}{
y_i^{*}
}
\end{aligned}$
&
$\begin{aligned}
&\bm{I}_{\mathcal V_0}
\sim \mathtt{Sample}(\sigma_{\rm d},\sigma_\mathcal D)\\
&\bm{R}
=
[\bm{0}^{\top},
 \bm{0}^{\top},
 \bm{I}_{\mathcal V_0}^{\top}]^{\top}
\end{aligned}$
\\[1.2ex]
\midrule

\makebox[\linewidth][c]{\textbf{Translation}}
&
$\begin{aligned}
&\bm{\Delta}_{\rm exact} \sim \mathcal{U}(0, \gamma_{\rm max})^n\\
&\bm{\Delta}_{\rm emp} \sim \mathcal{U}(0, \gamma_{\rm emp})^n\\
&(\bm{\Delta}_{\rm heur})_i \sim \mathcal{U}\left(0, \tfrac{\gamma_{\rm heur}}{y^*_i + \epsilon}\right)
\end{aligned}$
&
$\begin{aligned}
&\bm{\Delta}_{\rm exact}
\sim \mathcal{U}\{\Omega_{\gamma_{\rm max}}\}\\
&\bm{\Delta}_{\rm emp}
\sim \mathcal{U}\{\Omega_{\gamma_{\rm emp}}\}\\
&\scalebox{0.95}{$\displaystyle
\bm{\Delta}_{\rm heur}
\sim\mathcal{U}\{\Omega_{\gamma_{\rm heur}}\cap[\bm{0},\bm{h}]\}
$}
\end{aligned}$
\\
\bottomrule
\end{tabularx}
\end{table}

\subsection{Block-Structured Integer Programs}\label{sec:BSIP}
Block-structured integer programs capture problems with coupled subsystems, such as the capacitated network design problem and the dispatch of a distributed generation system in MIPLIB2017 \cite{MIPLIB}. Following the structures identified in Liu et al. \cite{liu2024milpstudio}, we consider two primary archetypes: BSIP-1, a pure block-diagonal structure with coupling constraints, and BSIP-2, which introduces an additional linking variable matrix. These are formulated by:
\begin{equation*}
\begin{minipage}{0.45\linewidth}
    \centering
    $\begin{bmatrix}
        \bm{D}_1 & & & \\
        & \bm{D}_2 & & \\
        & & \ddots & \\
        & & & \bm{D}_k \\
        \bm{B}_1 & \bm{B}_2 & \cdots & \bm{B}_k
    \end{bmatrix}$
    \\ \textit{(a) BSIP-1}
\end{minipage}
\hfill 
\begin{minipage}{0.5\linewidth}
    \centering
    $\begin{bmatrix}
        \bm{D}_1 & & & & \bm{F}_1 \\
        & \bm{D}_2 & & & \bm{F}_2 \\
        & & \ddots & & \vdots \\
        & & & \bm{D}_k & \bm{F}_k \\
        \bm{B}_1 & \bm{B}_2 & \cdots & \bm{B}_k & \bm{c}
    \end{bmatrix}$
    \\ \textit{(b) BSIP-2}
\end{minipage}
\end{equation*}

Unlike previous work that focuses on reconstructing specific real-world datasets, OAEG-ILP is designed with generality. We treat the submatrices $\bm{D_i}, \bm{B}_i$ as configurable components. This allows us to systematically study how their algebraic properties influence the computational difficulty of the resulting instance. Through the problem-specific design of individual blocks, these macroscopic block topologies can reproduce the operational logic of real-world applications.

For simplicity, we characterize the BSIP instances using two salient algebraic features: the sparsity $\sigma_{\rm s}$ and the number of blocks $ \sigma_{\rm blk}$. These features $\bm{\sigma} = (\sigma_{\rm s}, \sigma_{\rm blk})$ are sampled at each evolutionary iteration as
$
    \bm{\sigma}
    \sim
    \mathcal{U}\{\Theta_{\bm \sigma}^{\rm BSIP}
    \}.
$
In addition to structural features, the translation parameters $\gamma_{\rm emp}(\gamma_{\rm heur})$ are sampled from the structure-conditioned distribution $p^{\mathrm{BSIP}}(\cdot|\bm{\sigma})$.
Our generation process for BSIP unfolds in three stages:

\paragraph{Initialize the Base Problem} 
We begin by constructing a TU matrix, $\bm{A}_{\rm TU}\sim \mathtt{TU\_Generate}(n,m)$, using the hierarchical method detailed in Fig.~\ref{fig:TU_gen}. The objective vector  $\bm{c}$ and the integer RHS $\bm{b}$ are sampled from $\mathcal D_{\bm c}^{\rm BSIP}$ and $\mathcal D_{\bm b}^{\rm BSIP}$ respectively, where \(\mathcal D_{\bm c}^{\rm BSIP}
\!=\!\mathcal U(c_{\min},c_{\max})^m,
\mathcal D_{\bm b}^{\rm BSIP}
=\mathcal U\{b_{\min},b_{\min}+1,\ldots,b_{\max}\}^n.\)
Solving the LP defined by $(\bm{A}_{\rm TU},\bm{b},\bm{c})$ yields the integer optimum label $\bm{x}^*$, the corresponding dual optimum $\bm{y}^*$, as well as the sets of active constraints ($\mathcal{I}_{\rm act}$) and inactive constraints ($\mathcal{I}_{\rm inact}$). The pair $(\bm{x}^*, \bm{y}^*)$ is treated as the ground-truth solution and remains unchanged under all subsequent transformations.

\begin{algorithm}
\caption{\texttt{Rotate}$(\bm{A}_{\rm in}, \bm{b}_{\rm in},  \bm{x}^*, \bm{\sigma}, \mathcal{C})$}
\label{alg:rotate_op}
\SetKwInput{KwIn}{Input}
\SetKwInput{KwOut}{Output}
\SetKwFunction{FMain}{Rotate}

    \uIf{$\mathcal{C} = \text{BSIP}$}{
        \tcc{Rotate by adding a matrix component}
        Unpack rotation parameter: $(\sigma_{\rm s}, \sigma_{\rm blk}) \leftarrow \bm{\sigma}$\;
        
        Solve LP relaxation to get dual optimum $\bm{y}^*$ and active set $\mathcal{I}_{\rm act}$\;
        Select pivot index $k \in \mathcal{I}_{\rm act}$ such that $\bm{y}^*_k \neq 0$\;
        
        Initialize perturbation matrix $\bm{R}$ topology with $\sigma_{\rm blk}$ blocks and sparsity $\sigma_{\rm s}$\;
        
        Compute $\bm{R}_k \leftarrow -(\bm{R}_{\mathcal{I}_{\rm act}\setminus k}^\top \bm{y}^*_{\mathcal{I}_{\rm act}\setminus k}) / \bm{y}^*_k$\;
    }
    \ElseIf{$\mathcal{C} = \text{MIS}$}{
        \tcc{Rotate by concatenating constraints}

        Unpack rotation parameter: $(\sigma_{\rm d}, \sigma_{\mathcal{D}}) \leftarrow \bm{\sigma}$\;
        
        Identify variable sets: $\mathcal{V}_0 \leftarrow \{i \mid x^*_i=0\}$, $\mathcal{V}_1 \leftarrow \{j \mid x^*_j=1\}$\;

        Number of new constraints $K \leftarrow \lfloor n \times \sigma_{\rm d} \rfloor $\;

        Initialize $\bm{R} \leftarrow [\bm{0}_{n \times m}^\top, \bm{0}_{|\mathcal{M}| \times m}^\top]^\top$ \;
        
        \For{$k \leftarrow 1$ \KwTo $K$}{

            Sample $(i, j) \sim \bm{\sigma}_{\mathcal{D}}$ s.t. $i \in \mathcal{V}_0, j \in (\mathcal{V}_0 \cup \mathcal{V}_1)$\;
            
            Formulate cut: $\bm{a}' \leftarrow \bm{e}_i + \bm{e}_j$\;
            Concatenate $\bm{a}'$ to $\bm{R}$: $\bm{R}  \leftarrow \begin{bmatrix} \bm{R} \\ \bm{a}' \end{bmatrix}$\; 
        }

    }
    \Return $\bm{R}$\;
\end{algorithm}

\paragraph{Diversify Structure via Rotation}
To generate more realistic and diverse instances, we apply a rotation operator as described in Lines~$1$-$6$ of Algorithm \ref{alg:rotate_op}, which is designed to preserve the optimality of anchored primal and dual solutions.

The procedure first selects a random index $i$ such that $\bm{y}^*_i \neq 0$. 
Then we randomly generate a rotation matrix $\bm{R}_{(\mathcal{I}_{\rm act}\cup\mathcal{I}_{\rm inact})\setminus i}$ for all other $n-1$ constraints according to the block number $\sigma_{\rm blk}$ and sparsity $\sigma_{\rm s}$ decoded by parameter $\bm{\sigma}$. By partitioning the rotation matrix $\bm{R}_{(\mathcal{I}_{\rm act}\cup\mathcal{I}_{\rm inact})\setminus i}$ into two parts: $\bm{R}_{\mathcal{I}_{\rm act}\setminus i} \in \mathbb{Z}^{(|\mathcal{I}_{\rm act}|-1) \times m}$ and $\bm{R}_{\mathcal{I}_{\rm inact}} \in \mathbb{Z}^{|\mathcal{I}_{\rm inact}| \times m}$, the rotation for the $i$-th constraint, $\bm{R}_i$, is then calculated to satisfy:
\begin{equation}\label{eq:BSIP_rotation}
    \bm{R}_i = -\frac{\bm{R}_{\mathcal{I}_{\rm act}\setminus i}^\top\,\bm{y}^*_{\mathcal{I}_{\rm act}\setminus i}}{\bm{y}^*_i}.
\end{equation}
It ensures a special case of Theorem \ref{th:rotation1} that $\bm{R}_{\mathcal{I}_{\rm act}}^\top \bm{y}^* = \bm{0}$ to strictly keep $\bm x^*$ optimal. This single restriction still leaves $|\mathcal{I}_{\rm act}|-1$ degrees of rotational freedom, which provides sufficient flexibility to transform the initial TU matrix into the desired block-diagonal structure matrix without altering the optimum.

\begin{figure}
\centering
\begin{minipage}[t]{0.48\linewidth}
    \includegraphics[width=1\linewidth]{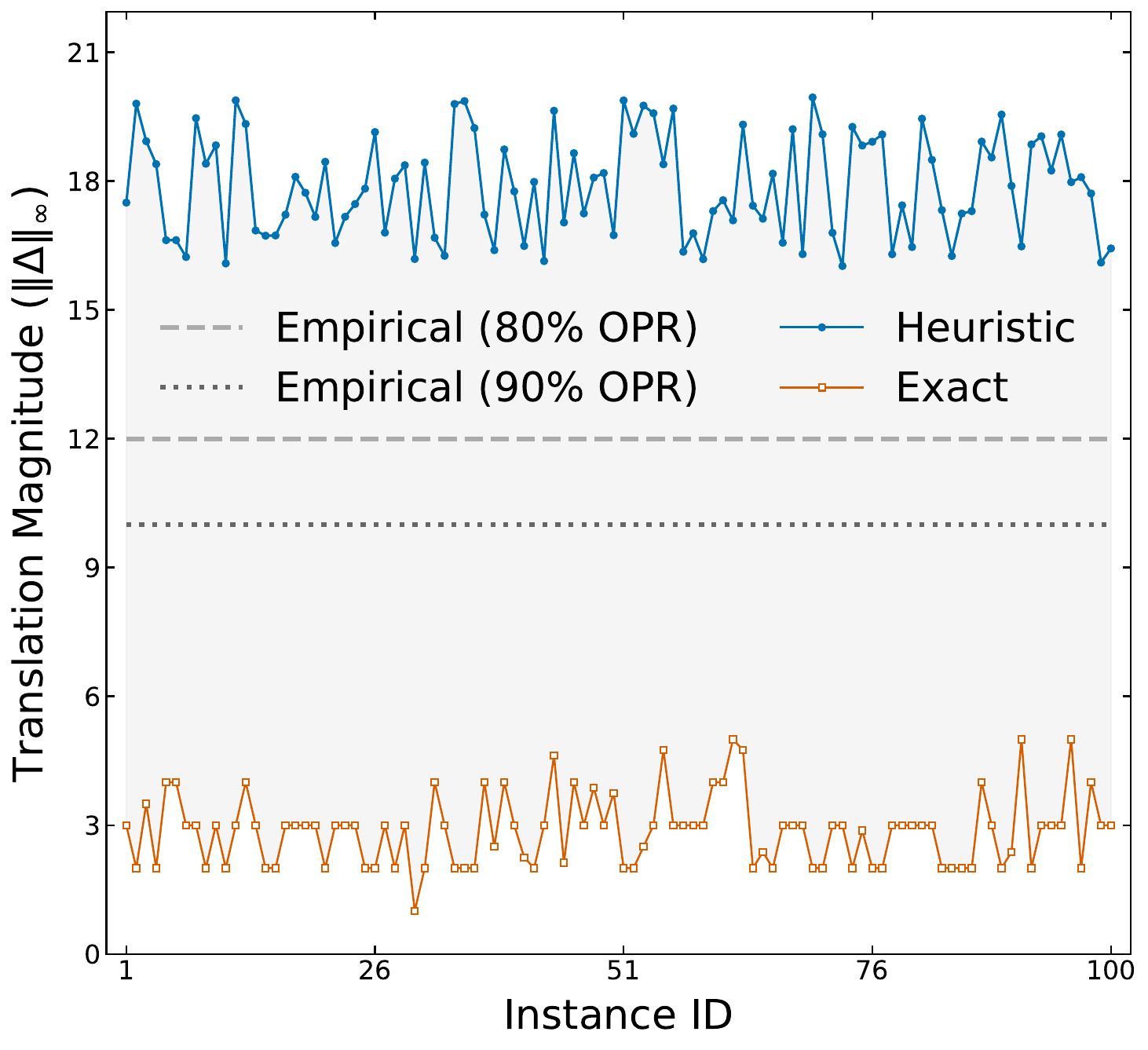}
\end{minipage}
\begin{minipage}[t]{0.48\linewidth}
\centering
    \includegraphics[width=1\linewidth]{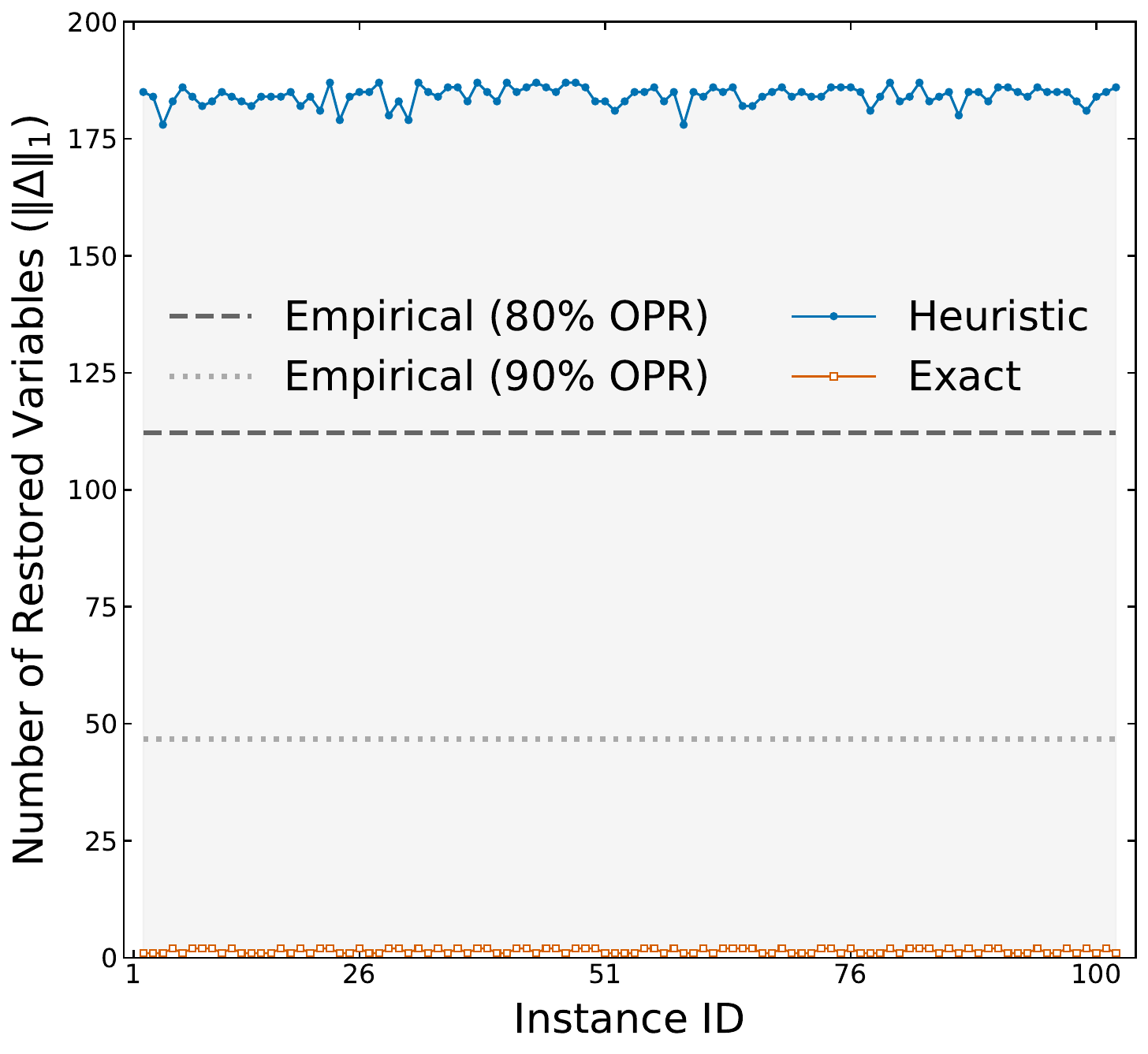}
\end{minipage}
\caption{Comparison of translation magnitudes under the exact, empirical, and heuristic strategies for BSIP ($L_\infty$ norm, left) and MIS ($L_1$ norm, right).}
\label{fig:differ trans norm}
\end{figure}

\paragraph{Calibrate Difficulty via Translation}

OAEG-ILP allows direct application of the exact, empirical, or heuristic translations formulated in \eqref{eq:exact}, \eqref{eq:empirical}, and \eqref{eq:heuristic}. In addition to the differences in Table~\ref{tab:translation_comparison}, the three strategies explore different ranges of the instance space. We quantify the magnitude of a translation vector $\bm{\Delta}$ using its $L_\infty$ norm, which captures the maximum RHS perturbation across constraints. As illustrated in Fig.~\ref{fig:differ trans norm} (left), the empirical and heuristic methods permit larger translation magnitudes than exact translation, enabling the exploration of instances with greater difficulty.

\begin{figure}

    \centering

    \includegraphics[width=0.45\linewidth]{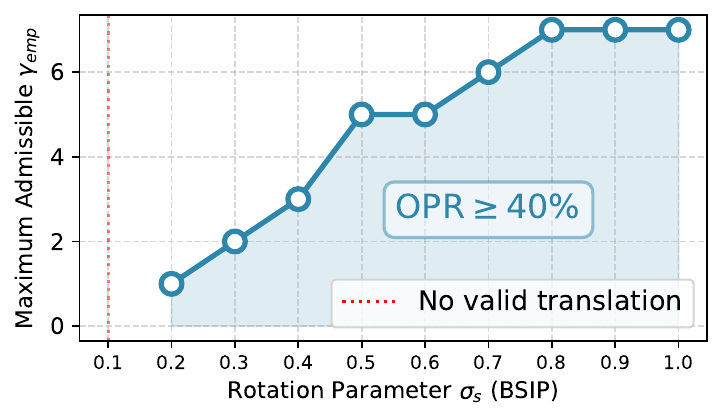}\hspace{0.05\linewidth}
    \includegraphics[width=0.45\linewidth]{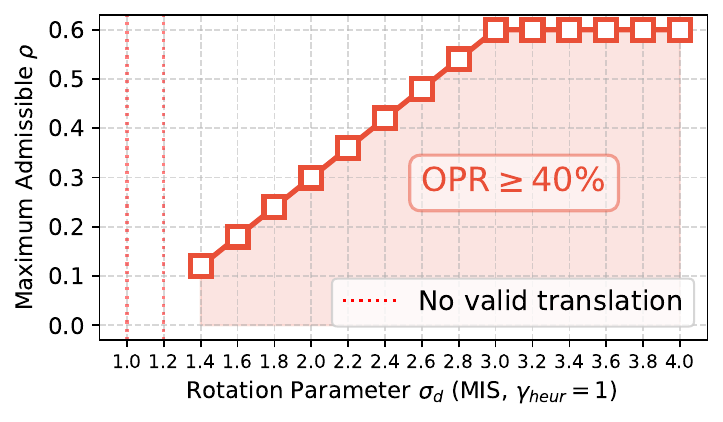}
    \\
    \includegraphics[width=0.45\linewidth]{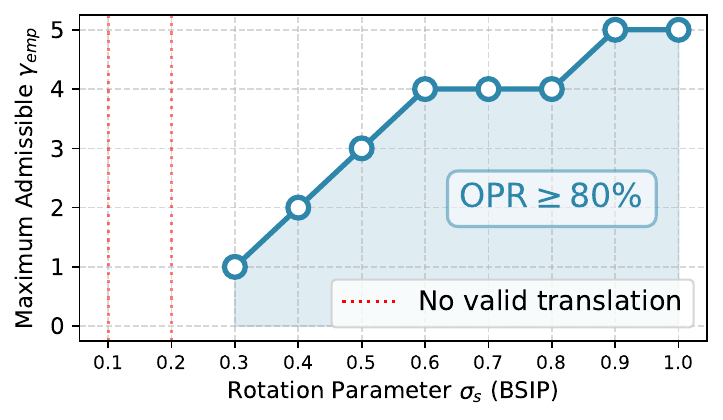}\hspace{0.05\linewidth}
    \includegraphics[width=0.45\linewidth]{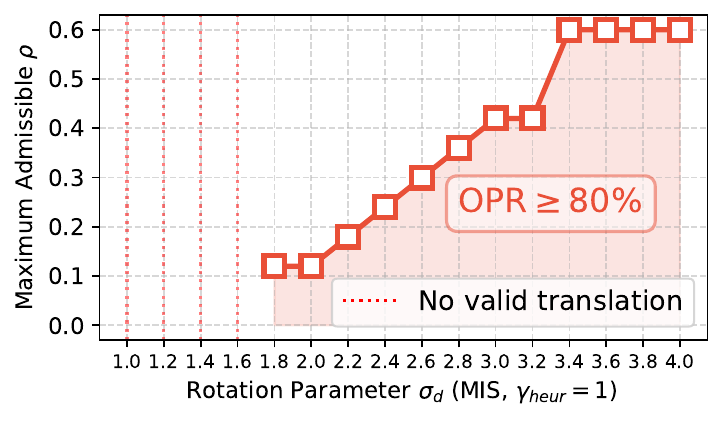}
    \caption{Parameter sensitivity of the rotation and translation operators under prescribed OPR for BSIP (left column) and MIS (right column).}
    \label{fig:sensitivity_analysis}
\end{figure}

In practical generation, each rotation setting $\bm{\sigma}$ requires a calibrated translation scale $\gamma_{\rm emp}$ that satisfies a prescribed OPR. Although changing $\bm{\sigma}$ generally requires recalibrating $\gamma_{\rm emp}$, this process can be accelerated by exploiting an approximately linear sensitivity relationship, as shown in Fig.~\ref{fig:sensitivity_analysis} (left). Once a parameter pair $(\bm{\sigma},\gamma_{\rm emp})$ is calibrated to achieve a desired OPR, it can not only support repeated instance generation but also provide a reference for calibrating nearby regions of the parameter space for the same target OPR.




\subsection{Maximum Independent Set}\label{sec:MIS}
While the preceding discussions have focused on variables within the general integer space $\mathbb{Z}^m$, it is crucial to demonstrate the utility of the framework in binary spaces $\{0, 1\}^m$. Therefore, we investigate the MIS as a representative case study. The standard ILP formulation for the MIS problem is defined as follows:
\begin{equation}\label{MIS format}
\begin{aligned}
\max \quad & \bm{1}^\top \bm{x} \\
\text{s.t.} \quad 
& x_i + x_j \leq 1, \quad \forall (i,j)\in E, \\
& \bm{x} \in \{0,1\}^m .
\end{aligned}
\end{equation}

Before detailing the operations, we define the MIS rotation parameters as $\bm{\sigma}=(\sigma_{\rm d},\sigma_{\mathcal D})\in\Theta_{\bm{\sigma}}^{\rm MIS}$, which control the density and topological distribution of newly added edges, respectively.
The translation parameter $\gamma$ denotes
$\gamma_{\rm max}$, $\gamma_{\rm emp}$, or $\gamma_{\rm heur}$,
depending on the translation mode.
In the empirical and heuristic modes, the translation parameter $\gamma$ is drawn from $p^{\mathrm{MIS}}(\cdot|\bm{\sigma})$ over the parameter space $\Theta_{\gamma}^\mathcal{\rm MIS}$.
Specifically, we introduce a masked-variable pool $\mathcal M$, which determines the variables available for subsequent restoration. We construct $\mathcal M$ by sampling $\lfloor \rho \times m \rfloor$ variables, such that $\rho$ controls the available translation capacity through the size of the pool.


\paragraph{Initialize Masked Constraint}
Since the vertex-edge incidence matrix of any bipartite graph is TU \cite{seymour_decomposition_1980}, our initial step is to generate a random bipartite incidence matrix $A_{\rm TU} \in \{0,1\}^{n\times m}$. Each row of $\bm{A}_{\rm TU}$ corresponds to an edge and thus contains two non-zero entries (ones), making it compliant with the constraint form of \eqref{MIS format}. 

To facilitate a subsequent translation, we randomly sample a variable set $\mathcal{M}$ containing $\lfloor \rho \times m \rfloor$ variables and add the constraints $x_k \leq 0,\forall k\in\mathcal{M}$, where $\rho \in (0,1)$ denotes the masking ratio. 
Appending a row with at most one nonzero entry $(\pm1)$ preserves TU \cite{seymour_decomposition_1980}. Hence, the augmented constraint matrix remains TU, while the masked-variable constraints reserve a controllable set of variables that can be restored during subsequent translation.

\begin{figure}
    \centering
    \includegraphics[width=0.98\linewidth]{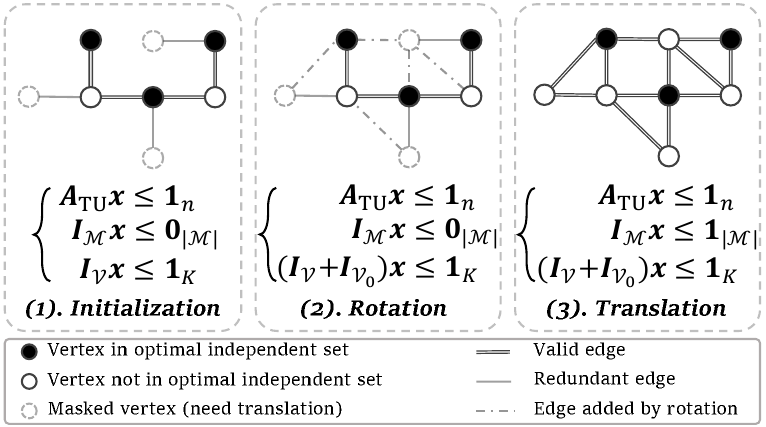}
    \caption{The process consists of three main steps: (1) Initialization: starting from a simple graph and an anchored maximum independent set label (black vertices), some vertices are masked (grayed out), rendering their incident edges redundant. (2) Rotation: new edges (dashed lines) are added while preserving optimality. (3) Translation: the masked vertices are restored along with all of their incident edges.}
    \label{fig:MIS}
\end{figure}

Within the algorithmic formalization, we extend our initialization framework by defining a MIS-specific generator $\mathtt{TU\_Generate}^{\text{MIS}}(n,m)$, which outputs the concatenated matrix $[\bm{A}_{\rm TU}^\top, \bm{I}_\mathcal{M}^\top]^\top$, where $\bm{I}_\mathcal{M}$ denotes the submatrix consisting of the rows of the identity matrix indexed by $\mathcal{M}$. Correspondingly, the RHS and objective vectors are drawn from deterministic distributions $\mathcal{D}_{\bm{b}}^{\text{MIS}} = [\bm{1}_{n}^\top, \bm{0}_{|\mathcal{M}|}^\top ]^\top$ and $\mathcal{D}_{\bm{c}}^{\text{MIS}} = \bm{1}_m$. This forms the initial constraint system $\left[\begin{smallmatrix} \bm{A}_{\rm TU}\\ \bm{I}_\mathcal{M}\end{smallmatrix}\right]\bm{x} \le \left[\begin{smallmatrix} \bm{1}_{n} \\ \bm{0}_{|\mathcal{M}|} \end{smallmatrix}\right]$,  yielding an optimal solution $\bm{x}^*$. As depicted in step 1 of Fig.~\ref{fig:MIS}, $\bm{x}^*$ represents the anchored maximum independent set label (black vertices). Meanwhile, the zero-bound constraints correspond to the ``masked'' vertices (grayed), thereby eliminating their incident edges from the current graph.

\paragraph{Add Rotation Matrix into Constraints}

We leverage these basic constraints $\bm{I}_{\mathcal{V}}\bm{x} \le \bm{1}_K$ to apply the rotation while adhering to the binary MIS constraint structure (where each row sums to exactly two). Specifically, we add zero-valued variables to rotate these basic constraints, which, according to Theorem \ref{th:rotation1}, preserves optimality of $\bm x^*$.

Let $\mathcal{V}_0 = \{ j \mid x^*_j=0\}$ denote the indices of zero-valued variables in the anchored label. To control the extent of rotation, a density parameter $\sigma_{\rm d}$ dictates the generation of $K = \lfloor\sigma_{\rm d} \times n\rfloor$ base constraints $\bm{I}_{\mathcal{V}}\bm{x} \le \bm{1}_K$, where $\bm{I}_{\mathcal{V}} \in \{0,1\}^{K \times m}$ is a matrix of one-hot row vectors sampled from $\mathcal{V}$. These are then paired with a one-hot matrix $\bm{I}_{\mathcal{V}_0} \in \{0,1\}^{K \times m}$ sampled from $\mathcal{V}_0$ according to a topological distribution $\sigma_{\mathcal{D}}$. This rotation transforms the implicit bounds into valid MIS constraints: $(\bm{I}_{\mathcal{V}} + \bm{I}_{\mathcal{V}_0})\bm{x} \le \bm{1}_K$. Consequently, appending these new constraints is equivalent to applying the overarching rotation matrix $\bm{R} = [\bm{0}_{n \times m}^\top, \bm{0}_{|\mathcal{M}| \times m}^\top, \bm{I}_{\mathcal{V}_0}^\top]^\top$.

The effect of the rotation is to transform the constraint block $\bm{I}_{\mathcal{V}}$ into a new matrix $\bm{I}_{\mathcal{V}} + \bm{I}_{\mathcal{V}_0}$. The constraint system before and after this operator is expressed as follows:

\begin{minipage}{0.35\linewidth}
\begin{equation*}
\begin{bmatrix} 
  \bm{A}_{\rm TU}\\ 
  \bm{I}_\mathcal{M} \\
  \bm{I}_{\mathcal{V}} 
\end{bmatrix}\bm{x} \le 
\begin{bmatrix} 
  \bm{1}_{n} \\ 
  \bm{0}_{|\mathcal{M}|}\\ 
  \bm{1}_{K} 
\end{bmatrix}
\end{equation*}
\end{minipage}
$\Rightarrow$\hspace{-0.5em}%
\begin{minipage}{0.57\linewidth}
\begin{equation}
\begin{bmatrix} 
  \bm{A}_{\rm TU}\\ 
  \bm{I}_\mathcal{M} \\ 
  \bm{I}_{\mathcal{V}} + \bm{I}_{\mathcal{V}_0} 
\end{bmatrix}\bm{x} \le 
\begin{bmatrix} 
  \bm{1}_{n} \\ 
  \bm{0}_{|\mathcal{M}|}\\ 
  \bm{1}_{K} 
\end{bmatrix}.
\label{eq:rotation}
\end{equation}
\end{minipage}
\vspace{0.4em}

It is trivial to verify that the rotation matrix defined as $\bm{R} = [\bm{0}_{n \times m}^\top, \bm{0}_{|\mathcal{M}| \times m}^\top, \bm{I}_{\mathcal{V}_0}^\top]^\top$ satisfies Theorem \ref{th:rotation1}. This step can be conceptualized as starting with an initial maximum independent set and progressively reintroducing $K$ edges into the initial bipartite graph, as shown in Fig.~\ref{fig:MIS}. Each edge addition is subject to a validity constraint, namely, it cannot connect two vertices that are both candidates of the given optimal solution.


\paragraph{Restore Masked Node} 
Restoring a masked variable by relaxing its constraint from $x_k \leq 0$ to $x_k \leq 1$ is mathematically equivalent to translating its constraint hyperplane by one unit, which corresponds to restoring nodes and their incident edges that were strategically deactivated during initialization (see Fig.~\ref{fig:MIS}). Since $\rho$ controls the size of the masked-variable pool $\mathcal{M}$, it indirectly determines the maximum attainable translation magnitude.

Following \eqref{eq:rotation}, the constraint system has $L=n+|\mathcal M|+K$ rows, with the masking constraints indexed by $J_{\mathcal M}=\{n+1,\ldots,n+|\mathcal M|\}$.
For a translation scale $\gamma\in[0,1]$, we define the admissible domain as
$$\Omega_\gamma=
\{\bm{\Delta}\in\{0,1\}^L:
\Delta_i=0\ \text{if }i\notin J_{\mathcal M},
\allowbreak
\|\bm{\Delta}\|_1<\gamma|\mathcal M|\}.$$
Thus, translation can restore at most
$\lfloor\gamma|\mathcal M|\rfloor$ masked nodes from masked-variable pool $\mathcal M$.

Notably, in the binary context of the MIS problem, the $L_1$ norm $\|\bm{\Delta}\|_1$ directly counts the restored nodes, providing a consistent criterion for assessing the global translation distance.
Based on this, we define three translation strategies for binary programming:
\begin{subequations}\label{eq:mis_translations}
\begin{align}
    &\text{1). \textit{Exact:}} \; \bm{\Delta}_{\rm exact} \sim \mathcal{U}\{\Omega_{\gamma_{\rm max}}\}, \label{eq:MISdeltaexact}\\ &\text{ with } \gamma_{\rm max} = \min_{\substack{ \bm{z}\in \mathbb{Z}^m, \bm{c}^\top \bm{z}>0 \\ \bm{x}^*+\bm{z} \in \{0,1\}^m}} \|[\bm{A}'(\bm{x}^*+\bm{z}) - \bm{b}']^+ \|_1/|\mathcal{M}|, \nonumber \\
    &\text{2). \textit{Empirical:}} \; \bm{\Delta}_{\rm emp} \sim \mathcal{U}\{\Omega_{\gamma_{\rm emp}}\}, \label{eq:MISdeltaemp} \\
    &\text{3). 
    \textit{Heuristic:}}\; \bm{\Delta}_{\rm heur}
\sim \mathcal{U}\{\bm{\Delta}\in\Omega_{\gamma_{\rm heur}}| \bm{\Delta}_{J_{\mathcal M}}\leq\bm h_{\mathcal M}\}, \label{eq:MISdeltaheur}\\
    &\text{ where } h_i=\mathbbm{1} \left[
(q_i^{ free}=q_i^{ out})
\vee(q_i^{ out}>q_i^{ in}+1)
\right]. \nonumber
\end{align}
\end{subequations}
Here, $\bm h_{\mathcal M}$ collects the indicators $h_i$ for $i\in\mathcal M$ in the same order as the rows of $\bm I_{\mathcal M}$. Thus, its $i$-th entry determines whether the corresponding masking constraint can be translated, i.e., whether $\Delta_{n+i}$ may equal one. The indicators are computed from the following LP-relaxation values for each masked vertex $i$:
\begin{equation*}
\left\{
\begin{aligned}
    &q^{\rm in}_i = \max \{ \bm{1}^\top \bm{x} \mid x_i=1, \bm{x} \in \mathcal{D}_{\mathcal{M}/i} \}, \\
    &q^{\rm out}_i = \max \{ \bm{1}^\top \bm{x} \mid x_i=0, \bm{x} \in \mathcal{D}_{\mathcal{M}/i} \}, \\
    &q^{\rm free}_i = \max \{ \bm{1}^\top \bm{x} \mid x_i \leq 1, \bm{x} \in \mathcal{D}_{\mathcal{M}/i} \},
\end{aligned}
\right.
\end{equation*}
where $\mathcal{D}_{\mathcal{M}/i} = \{ \bm{x} \in \mathbb{R}^m_+ \mid \bm{A}_{\rm TU} \bm{x} \leq \bm{1}, \bm{I}_{\mathcal{M} \setminus i}\bm{x} \leq \bm{0}, (\bm{I}_{\mathcal{V}} + \bm{I}_{\mathcal{V}_0}) \bm{x} \leq \bm{1}\}$. Intuitively, $q^{\rm in}_i$ measures the best LP value when vertex $i$ is forcibly included, $q^{\rm out}_i$ measures the value when $i$ is excluded, and $q^{\rm free}_i$ is the unconstrained LP with $x_i$ free in $[0,1]$. The triplet $(q^{\rm in}_i, q^{\rm out}_i, q^{\rm free}_i)$ therefore provides LP–sharp surrogates for the marginal influence of $x_i$. 
According to dual-guided translation in Eq.~\eqref{eq:heuristic}, the condition $q^{\rm free}_i = q^{\rm out}_i$ corresponds to a shadow price $y^*_i = 0$, while $q^{\rm out}_i > q^{\rm in}_i + 1$ implies a sufficiently small $y^*_i$. Since both conditions indicate minimal marginal impact on the LP relaxation, the corresponding translations are more likely to preserve the optimality of the anchored label.


\begin{algorithm}
\caption{\texttt{Translate}$(\bm{A}_{\rm in}, \bm{b}_{\rm in}, \bm{x}^*, \gamma, \mathcal{C})$}
\label{alg:translate_op}
\SetKwInput{KwIn}{Input}
\SetKwInput{KwOut}{Output}
\SetKwFunction{FMain}{Translate}

    \uIf{$\mathcal{C} = \text{BSIP}$}{
     
        \uIf{\text{mode} $=$ \text{Exact}}{
            Sample $\bm{\Delta}$ by \eqref{eq:exact}\;
            
        }
        \uElseIf{\text{mode} $=$ \text{Empirical}}{
            Sample $\bm{\Delta}$ by \eqref{eq:empirical}\;
        }
        \Else(\tcp*[h]{\text{mode} $=$ \text{Heuristic}}){
            Sample $\bm{\Delta}$ by \eqref{eq:heuristic}\;
        }
    }
    \ElseIf{$\mathcal{C} = \text{MIS}$}{
        Initialize translation vector $\bm{\Delta} \leftarrow \bm{0}$\;
        Identify masked set $\mathcal{M} \leftarrow \{ i \mid (\bm{b}_{\rm in})_i \le 0 \}$\;
        Initialize translation count $k \leftarrow 0, M_0\leftarrow|\mathcal{M}|$\;
        
        \While{$k < \lfloor \gamma M_0 \rfloor$ \textbf{and} $\mathcal{M} \neq \emptyset$}{
            Select and remove an index $i$ from $\mathcal{M}$\;
            
            \uIf{\text{mode} $=$ \text{Heuristic}}{
                Calculate LP surrogates: $q^{\rm in}_i, q^{\rm out}_i, q^{\rm free}_i$ (as defined in Sec. \ref{sec:MIS})\;
                \If{$(q^{\rm free}_i = q^{\rm out}_i) \lor (q^{\rm out}_i > q^{\rm in}_i + 1)$}{
                    $\Delta_i \leftarrow 1$\;
                    $k \leftarrow k + 1$\;
                }
            }
            \Else(\tcp*[h]{Exact or Empirical Mode}){
                $\Delta_i \leftarrow 1$\;
                $k \leftarrow k + 1$\;
            }
        }
    }
    \Return $\bm{\Delta}$\;
\end{algorithm}

We outline the practical implementation of the exact \eqref{eq:MISdeltaexact}, empirical \eqref{eq:MISdeltaemp}, and heuristic \eqref{eq:MISdeltaheur} translations in Algorithm \ref{alg:translate_op}. The MIS instantiation embeds graph-theoretic principles within the ILP formulations of rotation and translation operators. It therefore exhibits behavior similar to that observed for BSIP. As indicated by the MIS panels of Figs.~\ref{fig:differ trans norm}, empirical and heuristic translations permit larger translation magnitudes than exact translation. Fig.~\ref{fig:sensitivity_analysis} (right) also shows that, for each target OPR, the maximum masked-pool ratio $\rho$ increases approximately linearly with the rotation parameter $\sigma_{\rm d}$ ($\gamma_{\rm heur}=1.0$).


\section{Experiments}\label{exp}
This section first introduces the baseline models and experimental setup. We then evaluate the generation performance and practical utility of OAEG-ILP across a range of evaluation scenarios. Finally, we conduct ablation studies to examine the contributions of its principal components. All solving or training tasks are performed using the Gurobi Optimizer 12.0.1~\cite{gurobi} on AMD EPYC 7742 64-core processors and NVIDIA GeForce RTX 4090 GPUs.

\subsection{Model and Setting}\label{sec: setting}
\paragraph{Datasets}
To rigorously evaluate the performance of OAEG-ILP, we introduce a collection of baseline datasets for comparison with the generated instances. For the MIS problem, we generate baseline instances by following the well-established procedures detailed in Gasse et al. \cite{Gasse19}, which are denoted as the ``target data'' in the following experiments. The foundational ``base matrices" required for the initial TU constructions are generated using a standardized tool. Specifically, we utilize the public generation interface provided by the cmr library (\url{https://discopt.github.io/cmr/generators.html}) to produce these network matrices.

\begin{table*}
\centering
\caption{Solving time, B\&B nodes, and OPR for MIS instances using heuristic translation ($\gamma_{\rm heur}=1.0$). The experiments vary the rotation-density parameter $\sigma_{\rm d}$ and masked-pool ratio $\rho$, with $\sigma_{\mathcal D}\sim\mathcal U\{\cdot\}$.}
\label{exp.1.1}
\resizebox{0.95\textwidth}{!}{
\begin{tabular}{c|ccc|ccc}
\hline
& \multicolumn{3}{c|}{Size $=750$}
& \multicolumn{3}{c}{Size $=1500$}
\\
\cline{2-4} \cline{5-7}
& Sol. Time (s) & B\&B Nodes & OPR
& Sol. Time (s) & B\&B Nodes & OPR
\\
\hline

Target data
& $7.38 \pm 7.40$
& $420.68 \pm 1855.10$
& -- 
& $743.60 \pm 958.16$
& $4.03\mathrm{e}{+4} \pm 4.65\mathrm{e}{+4}$
& --
\\

\hline

$\sigma_{\rm d}=1,\ \rho=0.3$
& $0.03 \pm 0.01$
& $0.76 \pm 0.43$
& $96\%$
& $2.14 \pm 1.80$
& $45.23 \pm 38.60$
& $100\%$
\\

$\sigma_{\rm d}=1,\ \rho=0.4$
& $0.02 \pm 0.01$
& $1.00 \pm 0.38$
& $80\%$
& $4.85 \pm 3.12$
& $120.47 \pm 96.50$
& $92\%$
\\

$\sigma_{\rm d}=1,\ \rho=0.5$
& $0.02 \pm 0.01$
& $0.85 \pm 0.30$
& $75\%$
& $3.12 \pm 2.40$
& $85.60 \pm 62.10$
& $85\%$
\\

$\sigma_{\rm d}=2,\ \rho=0.3$
& $0.13 \pm 0.14$
& $1.00 \pm 0.00$
& $94\%$
& $8.31 \pm 6.40$
& $142.08 \pm 110.81$
& $94\%$
\\

$\sigma_{\rm d}=2,\ \rho=0.4$
& $18.70 \pm 38.20$
& $1.43\mathrm{e}{+3} \pm 6.95\mathrm{e}{+3}$
& $77\%$
& $215.39 \pm 340.20$
& $1.84\mathrm{e}{+4} \pm 3.12\mathrm{e}{+4}$
& $88\%$
\\

$\sigma_{\rm d}=2,\ \rho=0.5$
& $11.50 \pm 24.00$
& $842.98 \pm 3.50\mathrm{e}{+3}$
& $72\%$
& $148.88 \pm 165.12$
& $1.12\mathrm{e}{+4} \pm 1.90\mathrm{e}{+4}$
& $80\%$
\\

$\sigma_{\rm d}=3,\ \rho=0.3$
& $0.10 \pm 0.10$
& $1.00 \pm 0.00$
& $100\%$
& $4.17 \pm 3.90$
& $88.35 \pm 76.40$
& $100\%$
\\

$\sigma_{\rm d}=3,\ \rho=0.4$
& $81.92 \pm 317.14$
& $4.68\mathrm{e}{+3} \pm 2.47\mathrm{e}{+4}$
& $95\%$
& $624.45 \pm 515.02$
& $3.15\mathrm{e}{+4} \pm 5.40\mathrm{e}{+4}$
& $92\%$
\\

$\sigma_{\rm d}=3,\ \rho=0.5$
& $95.20 \pm 340.92$
& $5.12\mathrm{e}{+3} \pm 2.80\mathrm{e}{+4}$
& $85\%$
& $1.58\mathrm{e}{+3} \pm 190.64$
& $1.24\mathrm{e}{+5} \pm 1.65\mathrm{e}{+5}$
& $89\%$
\\

\hline
\end{tabular}
}
\end{table*}

\paragraph{Baselines}
We compare OAEG-ILP against several recent instance-generation baselines that are representative of statistical-driven and learning-driven generation. Unless otherwise specified, all baseline comparisons are conducted in a target-distribution-matching setting. Accordingly, OAEG-ILP uses structural statistics extracted from the dataset as generation priors to produce target-like instances.
\begin{itemize}
    \item Bowly \cite{bowly_generation_2020} is a constructive algebraic generation framework rooted in a knowledge-based design. It employs a deterministic constructor to decode this representation back into a standard linear programming formulation.
    \item G2MILP \cite{geng2023a} is a representative deep generative model that learns the statistical distribution of a target dataset by reconstructing masked constraints. It starts from a complete seed instance, masks one constraint, and replaces it using the VAE model. Repeating this ``mask-and-replace'' process for $\eta m$ iterations produces a perturbed instance.
    \item ACM-MILP \cite{acm} is a constraint editing method. Similar to G2MILP, this method adopts a ``mask-and-replace'' strategy. It focuses on selectively editing or adding constraints to control instance properties, such as computational difficulty, while maintaining feasibility.
\end{itemize}

\paragraph{Metrics}
We evaluate OAEG-ILP on two primary dimensions: the preservation of label optimality and the computational difficulty of the generated instances. For each instance, we solve it from scratch using an exact solver and record the best incumbent solution together with whether global optimality is certified. Based on these results, we compute the optimality-preservation rate (OPR). To assess computational difficulty, we report several standard performance indicators. These include the solving time (Sol. Time), the total number of branch-and-bound nodes (B\&B Nodes), and the LP gap \cite{nemhauser1999integer}, defined as $|(z_{LP}-z_{IP})/z_{LP}|$, which measures the relative distance between the linear relaxation objective $z_{LP}$ and the integer optimum objective $z_{IP}$.

\paragraph{Experimental Settings}
The BSIP experiments generate instances with $n=200$ constraints and $m=150$ variables. The coefficients used to construct the BSIP rotation matrix are drawn from $\mathcal U\{0,10\}$. The RHS and objective coefficients are sampled as
$\bm b\sim\mathcal U\{0,1,\ldots,10\}^{n}$ and
$\bm c\sim\mathcal U(0,10)^{m}$, respectively. We set 
\(
\Theta_{\bm\sigma}^{\rm BSIP}
=
\{\allowbreak 0.25, 0.50, 0.75, 1.00\}
\times
\{1,5,10,20\},
\Theta_{\gamma}^{\rm BSIP}
=
\{1,2,\ldots,10\},
\)
where the two components of $\bm\sigma$ correspond to $\sigma_{\rm s}$ and $\sigma_{\rm blk}$. For MIS, we consider two instance scales, $m\in\{750,1500\}$.
The rotation settings use $\sigma_{\rm d}\in\{1,2,3\}$ and a uniform edge-sampling distribution $\sigma_{\mathcal D}\sim\mathcal U\{\cdot\}$. The translation and masking parameters are selected from $\Theta_{\gamma}^{\rm MIS}
=\{0,0.1,\ldots,1.0\}$ and $\Theta_{\rho}^{\rm MIS}
=\{0.3,0.4,0.5\}$, respectively.

The generation process consists of offline calibration and online synthesis. The entire offline calibration process is conducted under a total time budget of 7,200\,s. For each rotation setting $\bm\sigma$, the distribution $p(\cdot|\bm\sigma)$ is initialized uniformly over $\Theta_\gamma$ and updated through evolutionary feedback during calibration. At each iteration, the sampled $\gamma$ is evaluated by solving the resulting offspring with a 100\,s time limit, and failed anchor certification triggers \texttt{AdaptiveDecay} with $\lambda_{\rm dec}=0.1$. The calibration associates candidate values of $\gamma_{\rm emp}$ with their observed OPRs. During online synthesis, a calibrated $\gamma_{\rm emp}$ corresponding to the desired OPR is selected to sample translation vectors without per-instance verification.

For general validation, the solver time limit is 1800\,s, the relative MIP gap is $10^{-5}$, and all remaining solver parameters retain their default values. The time limit is extended to 7200\,s when solving new instances for labels in the downstream experiments. If optimality is not certified within the corresponding time limit, we use the best feasible incumbent as the reference for estimating OPR and objective gap, and as the label for downstream training.
Unless otherwise specified, each parameter configuration yields 200 generated instances, each evolved from a separately initialized TU ancestor. The mean, standard deviation, and OPR are computed over the resulting 200 instances. 
For all baselines, we use the released implementations from their official repositories \cite{bowly_generation_2020,geng2023a,acm}. All downstream comparisons follow the same experimental settings as the original Predict-and-Search framework~\cite{han2023a}. Fixed random seed 42 is used for all stochastic components to support reproducibility. The code is available at \url{https://anonymous.4open.science/r/OAEG-ILP/}.

\begin{table*}
\centering
\caption{Solving time, B\&B nodes, LP gap, and OPR for BSIP-1 and BSIP-2 using empirical translation. For each configuration of $\sigma_{\rm blk}$ and $\sigma_{\rm s}$, $\gamma_{\rm emp}$ is calibrated to the largest value that maintains an OPR of approximately 80\%.}
\label{tab:bsip_translation}
\scriptsize
\setlength{\tabcolsep}{3.2pt}
\renewcommand{\arraystretch}{1.08}
\resizebox{0.95\textwidth}{!}{
\begin{tabular}{cc| cccc| cccc}
\hline
& &
\multicolumn{4}{c|}{BSIP-1}
&
\multicolumn{4}{c}{BSIP-2}
\\
\cline{3-6}
\cline{7-10}
$\sigma_{\rm blk}$
& $\sigma_{\rm s}$
& Sol. Time (s)
& B\&B Nodes
& LP Gap
& OPR
& Sol. Time (s)
& B\&B Nodes
& LP Gap
& OPR
\\
\hline

\multirow{4}{*}{1}
& 0.25
& \(206.52 \pm 396.01\)
& \(2.64\mathrm{e}{+5} \pm 5.79\mathrm{e}{+5}\)
& 0.330
& 85\%
& \(231.16 \pm 318.17\)
& \(3.84\mathrm{e}{+5} \pm 7.95\mathrm{e}{+5}\)
& 0.405
& 81\%
\\

& 0.50
& \(389.04 \pm 420.31\)
& \(3.84\mathrm{e}{+5} \pm 4.86\mathrm{e}{+5}\)
& 0.430
& 80\%
& \(84.55 \pm 220.15\)
& \(7.68\mathrm{e}{+4} \pm 2.20\mathrm{e}{+5}\)
& 0.387
& 80\%
\\

& 0.75
& \(101.19 \pm 242.46\)
& \(1.20\mathrm{e}{+5} \pm 1.02\mathrm{e}{+5}\)
& 0.422
& 84\%
& \(117.22 \pm 247.53\)
& \(1.21\mathrm{e}{+5} \pm 4.02\mathrm{e}{+5}\)
& 0.404
& 83\%
\\

& 1.00
& \(69.79 \pm 186.04\)
& \(7.48\mathrm{e}{+4} \pm 3.08\mathrm{e}{+5}\)
& 0.414
& 84\%
& \(49.32 \pm 120.22\)
& \(5.18\mathrm{e}{+4} \pm 1.76\mathrm{e}{+5}\)
& 0.410
& 81\%
\\

\hline

\multirow{4}{*}{5}
& 0.25
& \(102.63 \pm 282.39\)
& \(3.17\mathrm{e}{+5} \pm 1.20\mathrm{e}{+6}\)
& 0.244
& 84\%
& \(57.52 \pm 137.27\)
& \(1.73\mathrm{e}{+5} \pm 4.84\mathrm{e}{+5}\)
& 0.287
& 84\%
\\

& 0.50
& \(389.33 \pm 430.26\)
& \(8.36\mathrm{e}{+5} \pm 9.44\mathrm{e}{+5}\)
& 0.386
& 83\%
& \(220.34 \pm 334.74\)
& \(4.42\mathrm{e}{+5} \pm 6.99\mathrm{e}{+5}\)
& 0.393
& 82\%
\\

& 0.75
& \(350.83 \pm 402.56\)
& \(7.31\mathrm{e}{+5} \pm 9.32\mathrm{e}{+5}\)
& 0.408
& 84\%
& \(336.43 \pm 462.39\)
& \(6.74\mathrm{e}{+5} \pm 1.15\mathrm{e}{+6}\)
& 0.423
& 84\%
\\

& 1.00
& \(373.80 \pm 457.56\)
& \(8.75\mathrm{e}{+5} \pm 1.16\mathrm{e}{+6}\)
& 0.449
& 80\%
& \(347.11 \pm 395.08\)
& \(5.85\mathrm{e}{+5} \pm 8.19\mathrm{e}{+5}\)
& 0.451
& 91\%
\\

\hline

\multirow{4}{*}{10}
& 0.25
& \(29.34 \pm 159.87\)
& \(2.99\mathrm{e}{+5} \pm 1.82\mathrm{e}{+6}\)
& 0.041
& 82\%
& \(5.12 \pm 21.65\)
& \(2.81\mathrm{e}{+4} \pm 1.13\mathrm{e}{+5}\)
& 0.048
& 80\%
\\

& 0.50
& \(127.17 \pm 270.41\)
& \(4.11\mathrm{e}{+5} \pm 8.41\mathrm{e}{+5}\)
& 0.252
& 83\%
& \(80.80 \pm 222.13\)
& \(2.59\mathrm{e}{+5} \pm 7.43\mathrm{e}{+5}\)
& 0.268
& 80\%
\\

& 0.75
& \(140.15 \pm 287.33\)
& \(4.47\mathrm{e}{+5} \pm 9.81\mathrm{e}{+5}\)
& 0.299
& 85\%
& \(126.32 \pm 244.41\)
& \(4.15\mathrm{e}{+5} \pm 9.00\mathrm{e}{+5}\)
& 0.348
& 81\%
\\

& 1.00
& \(161.25 \pm 244.91\)
& \(4.81\mathrm{e}{+5} \pm 7.59\mathrm{e}{+5}\)
& 0.362
& 82\%
& \(145.34 \pm 233.29\)
& \(4.13\mathrm{e}{+5} \pm 8.49\mathrm{e}{+5}\)
& 0.395
& 85\%
\\

\hline

\multirow{4}{*}{20}
& 0.25
& \(131.01 \pm 256.11\)
& \(1.28\mathrm{e}{+6} \pm 2.61\mathrm{e}{+6}\)
& 0.004
& 84\%
& \(126.79 \pm 248.84\)
& \(1.26\mathrm{e}{+6} \pm 2.64\mathrm{e}{+6}\)
& 0.004
& 82\%
\\

& 0.50
& \(35.74 \pm 178.69\)
& \(3.18\mathrm{e}{+5} \pm 1.60\mathrm{e}{+6}\)
& 0.031
& 86\%
& \(13.72 \pm 58.50\)
& \(1.20\mathrm{e}{+5} \pm 5.78\mathrm{e}{+5}\)
& 0.049
& 82\%
\\

& 0.75
& \(24.50 \pm 88.08\)
& \(1.34\mathrm{e}{+5} \pm 5.33\mathrm{e}{+5}\)
& 0.123
& 88\%
& \(22.00 \pm 65.32\)
& \(9.12\mathrm{e}{+4} \pm 3.00\mathrm{e}{+5}\)
& 0.193
& 81\%
\\

& 1.00
& \(120.29 \pm 284.96\)
& \(5.72\mathrm{e}{+5} \pm 1.52\mathrm{e}{+6}\)
& 0.236
& 79\%
& \(37.52 \pm 80.78\)
& \(1.46\mathrm{e}{+5} \pm 3.40\mathrm{e}{+5}\)
& 0.248
& 85\%
\\

\hline
\end{tabular}
}
\end{table*}

\subsection{Generation Performance}
\subsubsection{Instance Characteristics}

We evaluate computational difficulty in terms of solving time, the number of B\&B nodes, and the LP gap, while assessing the preservation of label optimality using OPR and relative objective gap.
For each parameter configuration, the results are computed over 200 independently generated instances and summarized in Table~\ref{exp.1.1} for MIS and Table~\ref{tab:bsip_translation} for BSIP.

For MIS experiments, we set $\sigma_{\mathcal D}\sim\mathcal U\{\cdot\}$ and $\gamma_{\rm heur}=1.0$.
OAEG-ILP then provides fine-grained control over the properties of the generated instances by fine-tuning the rotation $\sigma_{\rm d}$ and the masked-pool ratio $\rho$, as shown in Table \ref{exp.1.1}. The experimental results reveal that increasing the ratio $\rho$ indirectly determines the maximum attainable translation magnitude and instance difficulty. In contrast, the rotation parameter is pivotal for preserving optimality. Taken together, these mechanisms enable the generation of diverse benchmarks spanning a wide difficulty range and candidate labels with a high OPR.

\begin{figure}
    \centering
    \includegraphics[width=1\linewidth]{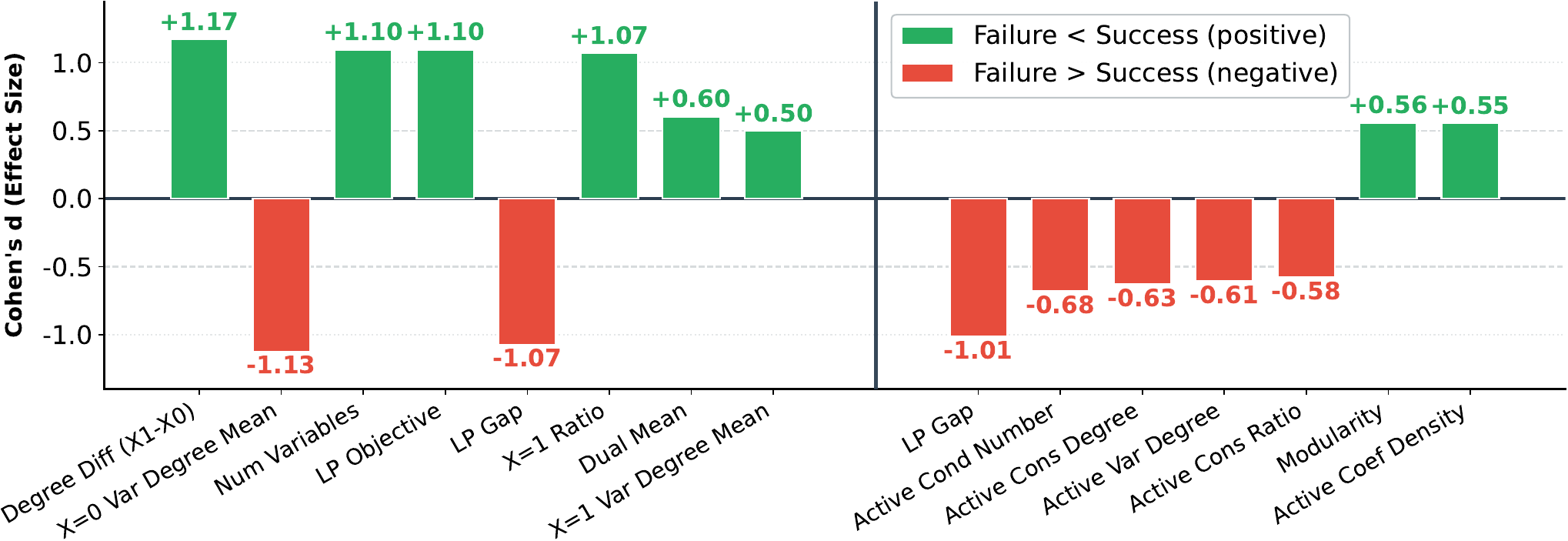}
    \caption{Feature analysis of failure versus success instances (Significant features with $p < 0.05$)}
    \label{fig: Analysis of Failure}
\end{figure}

To better understand when optimality preservation fails, we further analyze the structural differences between successful and failed instances in MIS. Fig.~\ref{fig: Analysis of Failure} reports the significant features identified by the statistical comparison. The results show that failed instances exhibit larger LP gaps and higher condition numbers. Such instances are more likely to lose optimality of the anchored label under uniform translation, which is consistent with intuition.

As presented in Table~\ref{tab:bsip_translation} for BSIP, we evaluated instances representing distinct ILP structures across varying block number $\sigma_{\rm blk}$ and submatrix sparsity levels $\sigma_{\rm s}$. For each structural configuration, we calibrate $\gamma_{\rm emp}$ and select the largest value that maintains an empirical OPR of approximately \(80\%\). A key observation is the high variance in solver performance across these complex, structured instances, indicating a significant range of computational difficulties. These instances are not only comparable in challenge to established benchmarks but can also be configured to exhibit desired levels of computational difficulty.

The OPR results in Table~\ref{exp.1.1} and \ref{tab:bsip_translation} do not quantify the quality of anchored labels that lose optimality. We therefore evaluate the relative objective gap, defined as
\(\frac{\left|\bm c^\top\bm x^{\rm anc}-\bm c^\top\bm x^*\right|}{\max\{1,|\bm c^\top\bm x^*|\}}\times100\%\). The proportions of labels in each gap interval are computed separately for each configuration and then averaged over 18 MIS configurations and 16 configurations each for BSIP-1 and BSIP-2. The resulting distributions are reported in Table~\ref{tab:label_quality}. Most anchored labels remain close to the certified optimum, with only a limited proportion exceeding a $5\%$ gap. These results provide empirical evidence that OAEG-ILP generates high-quality candidate solution labels even when exact label optimality is not retained.


\begin{table}
\centering
\caption{Distribution of relative objective gap between the anchored candidate labels and the certified optima.}
\label{tab:label_quality}
\setlength{\tabcolsep}{8pt}
\resizebox{\linewidth}{!}{
\begin{tabular}{l|cccc}
\hline
& Certified optimal
& $\bm{(0\%,1\%]}$
& $\bm{(1\%,5\%]}$
& $\bm{>5\%}$ \\
\hline
MIS    & 90.06\% & 9.59\% & 0.29\% & 0.05\% \\
BSIP-1 & 84.30\% & 7.39\% & 5.17\% & 3.14\% \\
BSIP-2 & 84.24\% & 6.33\% & 6.01\% & 3.42\% \\
\hline
\end{tabular}}
\end{table}

\subsubsection{Distribution Similarity}\label{exp-Instance Similarity}
We conducted an instance similarity analysis on MIS instances with $m=750$. The results are summarized in Table \ref{exp:similarity}, where metric values closer to those of the target data indicate better alignment with the target distribution. We first set $\rho=0.4$ and employ heuristic translation with $\gamma_{\rm heur}=1.0$. To aim for distribution matching, we profile the target data by extracting key structural features. In the case of MIS, this feature is the variable degree distribution. We incorporate this distribution as a prior to $\sigma_{\cal D}$ and $\sigma_{\rm d}$ during the rotation step, thereby steering the addition of new constraints to align with the target data. For G2MILP and ACM-MILP, we follow their original generation procedures, with \(\eta\) controlling the extent of perturbation.

As shown in Table~\ref{exp:similarity}, OAEG-ILP closely matches the difficulty characteristics of the target data in terms of solving time and B\&B nodes, with these two metrics highlighted in bold. However, it does not achieve the highest similarity scores, which measure the structured similarity between two sets of instances as defined by Geng et al. \cite{geng2023a}. This is an expected outcome that highlights a fundamental difference in methodology. The baseline methods G2MILP and ACM-MILP primarily operate under a ``mask-and-replace" mechanism, which is essentially a perturbative approach. They start with a complete, real-world instance and make localized modifications. Specifically, for these baselines, setting the parameter $\eta$ to 0 would yield a similarity score of 1, as it is equivalent to making no changes to the original instances.

In contrast, OAEG-ILP adopts a constructive mechanism, through which instances are synthesized from scratch. This fundamental distinction explains why our similarity scores may not reach the absolute maximum. Although further tuning of the distribution $\sigma_{\rm d}$ may help bridge this gap, the main objective of this experiment is to demonstrate that OAEG-ILP is capable of generating instances that closely mirror the statistical characteristics of the target data.
\begin{table}
\centering
\caption{Solving time, B\&B nodes, similarity, and OPR for our method and baselines, evaluated at different $\eta$ levels.}
\setlength{\tabcolsep}{8pt}
\resizebox{1\linewidth}{!}{
\begin{tabular}{cccccc}
\hline
        Parameter & Methods                  
        & Sol. Time (s) & B\&B Nodes & Similarity & OPR  \\

\hline
/ & Target data  & $1.25 \pm 1.77$  & $11.86 \pm 30.53$  &  -- & -- \\
\hline
/&Bowly    &  $0.07 \pm 0.01$ & $0.00 \pm 0.00$  & $0.23$   &  -- \\
\hline
\multirow{2}{*}{$\eta=0.01$}
&G2MILP    & $1.31\pm 1.84$  & $12.49 \pm 27.69$  &   \textbf{0.97}  &  --  \\
&ACM-MILP    & $1.14\pm1.32$  & $13.96\pm34.54$  & $0.81$   &  --    \\
\hline
\multirow{2}{*}{$\eta=0.05$}
&G2MILP    & $1.39 \pm 1.95$  & $16.05 \pm 53.97$  &  $0.90$  & -- \\
&ACM-MILP    & $1.19 \pm 2.20$  & $12.82 \pm 33.50$  & $0.59$  &  --   \\
\hline
\multirow{2}{*}{$\eta=0.1$}
&G2MILP    & $1.37 \pm 2.22$  & $15.11\pm 43.48$  &  $0.82$   &  -- \\
&ACM-MILP  & $0.87 \pm 1.33$  & $8.35 \pm 25.50$  & $0.53$  &  --   \\
\hline
\multirow{2}{*}{$\eta=0.2$}
&G2MILP    & $1.01\pm1.23 $  & $10.20 \pm 29.74 $  &  $0.72 $ &  --   \\
&ACM-MILP  & $0.75 \pm 1.16$  & $8.57 \pm 27.86$  & $0.52$  &  --   \\
\hline
  /&OAEG-ILP   & $\mathbf{1.23} \pm \mathbf{1.80}$  & $\mathbf{11.43} \pm \mathbf{36.46}$  & $0.86$ & $\boldsymbol{93\%}$ \\
\hline
\end{tabular}
}
\label{exp:similarity}
\end{table}

\begin{figure}
\centering
\begin{minipage}[t]{0.48\linewidth}
    \includegraphics[width=1\linewidth]{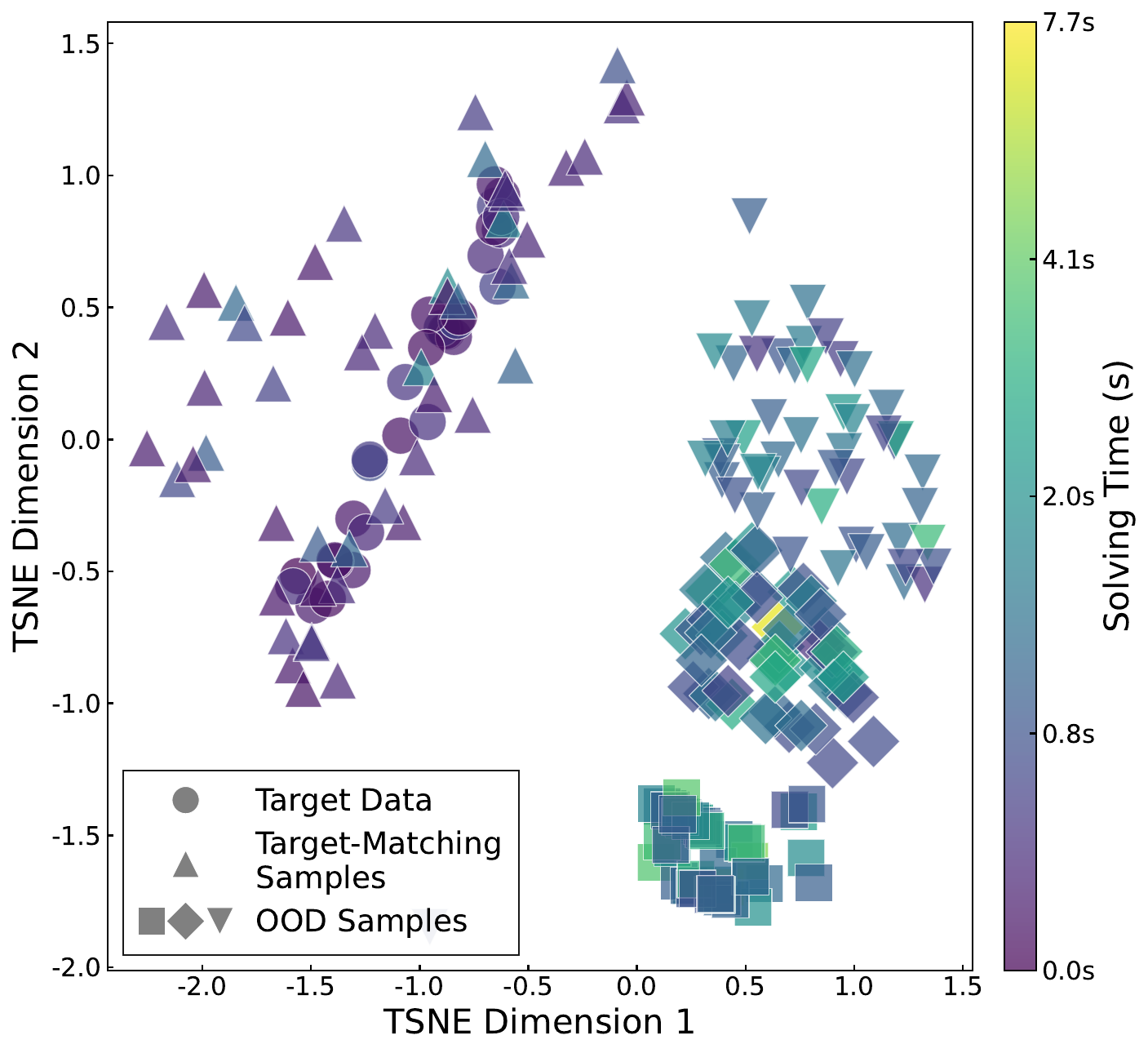}
\end{minipage}
\begin{minipage}[t]{0.48\linewidth}
\centering
    \includegraphics[width=1\linewidth]{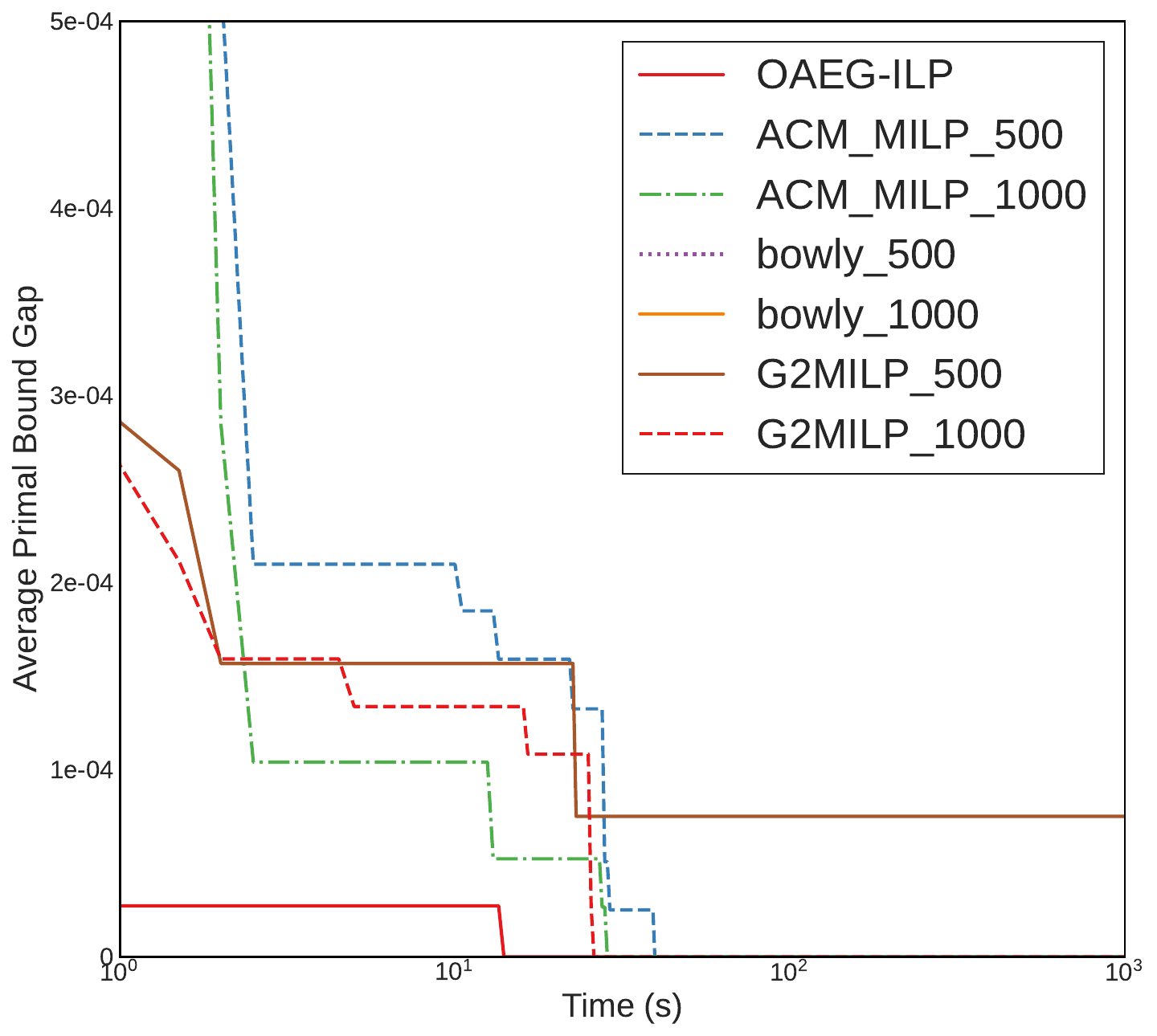}
\end{minipage}
\caption{(Left) t-SNE comparison between target, reconstructed, and OOD data; (Right) average primal bound gap over solving time for models trained on corresponding datasets.}
\label{fig:milp_visualization}
\end{figure}

Beyond imitation, this constructive mechanism naturally facilitates the generation of out-of-distribution (OOD) instances, which can serve as a robust training or test set to bridge the generalization gap for practical realism \cite{geisler2022generalization, SMITHMILES2015102}. Specifically, OAEG-ILP controls the structural deviation from the target distribution by adjusting \(\sigma_{\rm d}\) and thereby generates diverse OOD instances. As corroborated by Fig.~\ref{fig:milp_visualization} (left), generated instances evaluated in Table~\ref{exp:similarity} can overlap with the target data distribution. The framework also explores new, uncharted regions of the feature space, forming diverse OOD clusters.

\subsubsection{Framework Extensibility}\label{sec:miplib_generation}
\begin{figure}
\centering
    \includegraphics[width=1\linewidth]{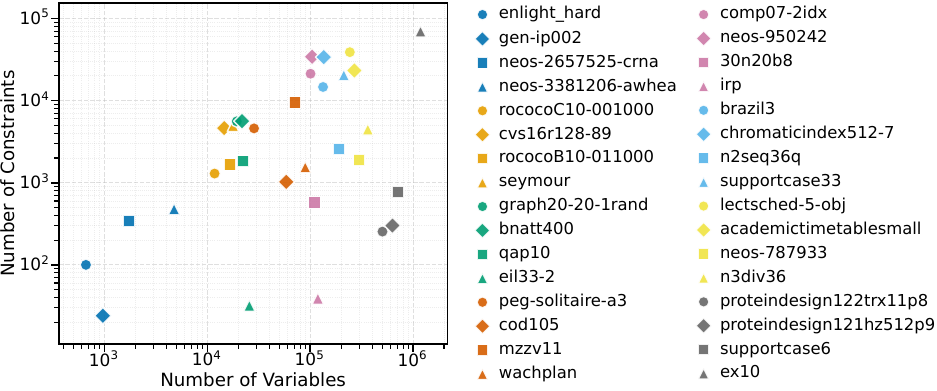}
\caption{Selected MIPLIB Instances: numbers of Variables and Constraints.}
\label{fig:scatter_instance}
\end{figure}
To evaluate the applicability of rotation and translation operators beyond the two problem-specific settings, we conduct generation experiments on 32 instances selected from MIPLIB \cite{MIPLIB}. These instances span a broad range of problem scales, variable compositions, constraint sparsity levels, and application domains. The dimensions of the selected instances are summarized in Fig.~\ref{fig:scatter_instance}.

\begin{table}
\centering
\caption{Solving time, optimal objective value, OPR, and generation time for selected instances in MIPLIB. Solving time and objective value are reported in ``generated (original)''.}
\label{tab:miplib_constructive_generation}
\scriptsize
\setlength{\tabcolsep}{3.2pt}
\renewcommand{\arraystretch}{1.08}
\resizebox{\columnwidth}{!}{
\begin{tabular}{l|cccc}
\hline
Instance
& Sol. Time (s)
& Opt. Value
& OPR
& Gen. Time (s)
\\
\hline

\texttt{30n20b8}
& \(2.81\ (2.10)\)
& \(288.60\ (302.00)\)
& $86\%$
& $2.63$
\\

\texttt{bnatt400}
& \(28.14\ (32.52)\)
& \(0.900\ (1.00)\)
& $97\%$
& $2.55$
\\

\texttt{cod105}
& \(41.51\ (38.46)\)
& \(-15.07\ (-12.00)\)
& $100\%$
& $2.76$
\\

\texttt{comp07-2idx}
& \(19.34\ (21.67)\)
& \(16.23\ (6.00)\)
& $85\%$
& $25.55$
\\

\texttt{cvs16r128-89}
& \(1800\ (1800)\)
& \(-97.47\ (-97.00)\)
& $89\%$
& $19.87$
\\

\texttt{eil33-2}
& \(0.72\ (0.80)\)
& \(1162.33\ (934.01)\)
& $95\%$
& $0.552$
\\

\texttt{enlight\_hard}
& \(0.003\ (0.008)\)
& \(39.40\ (37.00)\)
& $86\%$
&$ 0.020$
\\

\texttt{gen-ip002}
& \(33.24\ (38.05)\)
& \(-4702.65\ (-4783.73)\)
& $100\%$
& $2.40$
\\

\texttt{graph20...nd}
& \(80.12\ (74.39)\)
& \(-8.47\ (-9.00)\)
& $80\%$
& $4.45$
\\

\texttt{mzzv11}
& \(6.81\ (3.69)\)
& \(-21170\ (-21718)\)
& $81\%$
& $3.73$
\\

\texttt{neos-950242}
& \(14.11\ (12.31)\)
& \(4.00\ (4.00)\)
& $100\%$
& $9.84$
\\

\texttt{neos-26...na}
& \(1800\ (1800)\)
& \(1.81\ (1.81)\)
& $100\%$
& $0.078$
\\

\texttt{neos-33...ea}
& \(2.84\ (2.49)\)
& \(419.47\ (453.00)\)
& $96\%$
& $0.949$
\\

\texttt{peg-sol...a3}
& \(22.39\ (32.04)\)
& \(1.03\ (1.00)\)
& $100\%$
& $21.27$
\\

\texttt{qap10}
& \(17.77\ (15.45)\)
& \(354.47\ (340.00)\)
& $100\%$
& $17.83$
\\

\texttt{rococoB...00}
& \(571.49\ (546.91)\)
& \(19449\ (19449)\)
& $87\%$
& $9.41$
\\

\texttt{rococoC...00}
& \(12.47\ (17.31)\)
& \(11460\ (11460)\)
& $95\%$
& $4.28$
\\

\texttt{seymour}
& \(482.84\ (443.27)\)
& \(420.20\ (423.00)\)
& $84\%$
& $3.34$
\\

\texttt{wachplan}
& \(27.33\ (20.87)\)
& \(-7.90\ (-8.00)\)
& $93\%$
& $1.15$
\\

\texttt{acad...small}
& \(150.15\ (296.40)\)
& \(207.15\ (157.30)\)
& $89\%$
& $18.51$
\\

\texttt{brazil3}
& \(239.16\ (183.15)\)
& \(24.05\ (24.00)\)
& $98\%$
& $10.59$
\\

\texttt{chromat...-7}
& \(0.25\ (0.26)\)
& \(3.65\ (4.00)\)
& $100\%$
& $2.20$
\\

\texttt{ex10}
& \(13.70\ (16.30)\)
& \(294.45\ (100.00)\)
& $91\%$
& $6.11$
\\

\texttt{irp}
& \(0.68\ (1.04)\)
& \(53125\ (12159)\)
& $86\%$
& $0.910$
\\

\texttt{lect...5-obj}
& \(28.65\ (19.66)\)
& \(52.55\ (24.00)\)
& $95\%$
&$ 22.69$
\\

\texttt{n2seq36q}
& \(2.36\ (2.82)\)
& \(114541\ (52200)\)
& $85\%$
& $2.91$
\\

\texttt{n3div36}
& \(75.65\ (127.63)\)
& \(520600\ (130800)\)
& $83\%$
& $4.48$
\\

\texttt{neos-787933}
& \(1.31\ (0.839)\)
& \(47.20\ (30.00)\)
& $100\%$
& $1.92$
\\

\texttt{prot121...p9}
& \(1690.49\ (1800)\)
& \(1473.00\ (1473.00)\)
& $100\%$
& $92.39$
\\

\texttt{prot122...p8}
& \(727.97\ (659.56)\)
& \(1746.90\ (1747.00)\)
& $100\%$
& $39.18$
\\

\texttt{support...33}
& \(13.30\ (10.20)\)
& \(-315.75\ (-345.00)\)
& $88\%$
& $12.42$
\\

\texttt{supportcase6}
& \(53.60\ (43.59)\)
& \(52116\ (51906)\)
& $94\%$
& $10.89$
\\

\hline
\end{tabular}
}
\end{table}


For each target instance
$\mathcal{M}^{\rm tar}=(\bm A^{\rm tar},\bm b^{\rm tar},\bm c^{\rm tar})$ and its optimal solution $\bm x^*$, we generate 100 instances using a procedure analogous to the BSIP instantiation in Section \ref{sec:BSIP}. 
We first perturb $\bm x^*$ to obtain $\tilde{\bm x}$, using sparse Bernoulli flips for binary variables and discrete uniform steps for general-integer variables. TU initialization then provides a matrix $\bm A_{\rm TU}$ and an instance with a known optimal solution. We translate its RHS to obtain $\bm b_{\rm TU}$ such that $\tilde{\bm x}$ is optimal for the resulting TU instance under the objective $\bm c^{\rm tar}$.
Let $\bm G$ be a zero-mean Gaussian perturbation applied only to the nonzero entries of $\bm A^{\rm tar}$.
We set $\bm R=\bm A^{\rm tar}+\bm G$ and adjust the $i$-th row of $\bm G$ so that $\bm R_i$ satisfies \eqref{eq:BSIP_rotation}, where $i\in\mathcal I_{\rm act}$ and $y_i^*>0$. This ensures $\bm R_{\mathcal I_{\rm act}}^\top\bm y^*=\bm0$ and yields $\bm A^{\rm gen}=\bm A_{\rm TU}+\bm R$.
Applying the heuristic translation in \eqref{eq:heuristic} then gives $\bm b^{\rm gen}=\bm b_{\rm TU}+\bm R\tilde{\bm x}+\bm\Delta_{\rm heur}$.
The resulting instance $(\bm A^{\rm gen},\bm b^{\rm gen},\bm c^{\rm tar})$, paired with the label $\tilde{\bm x}$, enters the evolutionary framework, where feedback on label optimality is used to calibrate $\gamma_{\rm heur}$.

After offline calibration, the generated instances are independently solved to evaluate their computational characteristics and label quality. As reported in Table~\ref{tab:miplib_constructive_generation}, it performs target-conditioned rather than unconstrained generation, producing variants whose solving time and optimal objective value (Opt. Value) are generally comparable to those of their corresponding target instances. Moreover, the OPR is at least $80\%$ for most target instances. These results demonstrate that OAEG-ILP can expand the MIPLIB  benchmark with target-centered variants. The generated variants exhibit differences in constraint characteristics, objective values, and solver difficulty while achieving high preservation rates of optimality.

\subsubsection{Downstream Utility}
We assess the utility of OAEG-ILP on MIS instances with $m=1500$ using the GNN-guided predict-and-search framework \cite{han2023a}, which requires labeled datasets for supervised training. The base train/validation/test split is 250/50/100 instances. Following the matching protocol and parameter setting used in the Distribution Similarity experiment, each generator produces target-like instances to augment the base training set. For the baseline generators, labels are obtained by solving each instance, whereas OAEG-ILP directly uses the anchors as candidate labels. Apart from the training-set composition and label acquisition, other settings are identical across methods.
\begin{figure}
    \centering
    \begin{minipage}{0.48\linewidth}
        \centering
        \includegraphics[width=\textwidth]{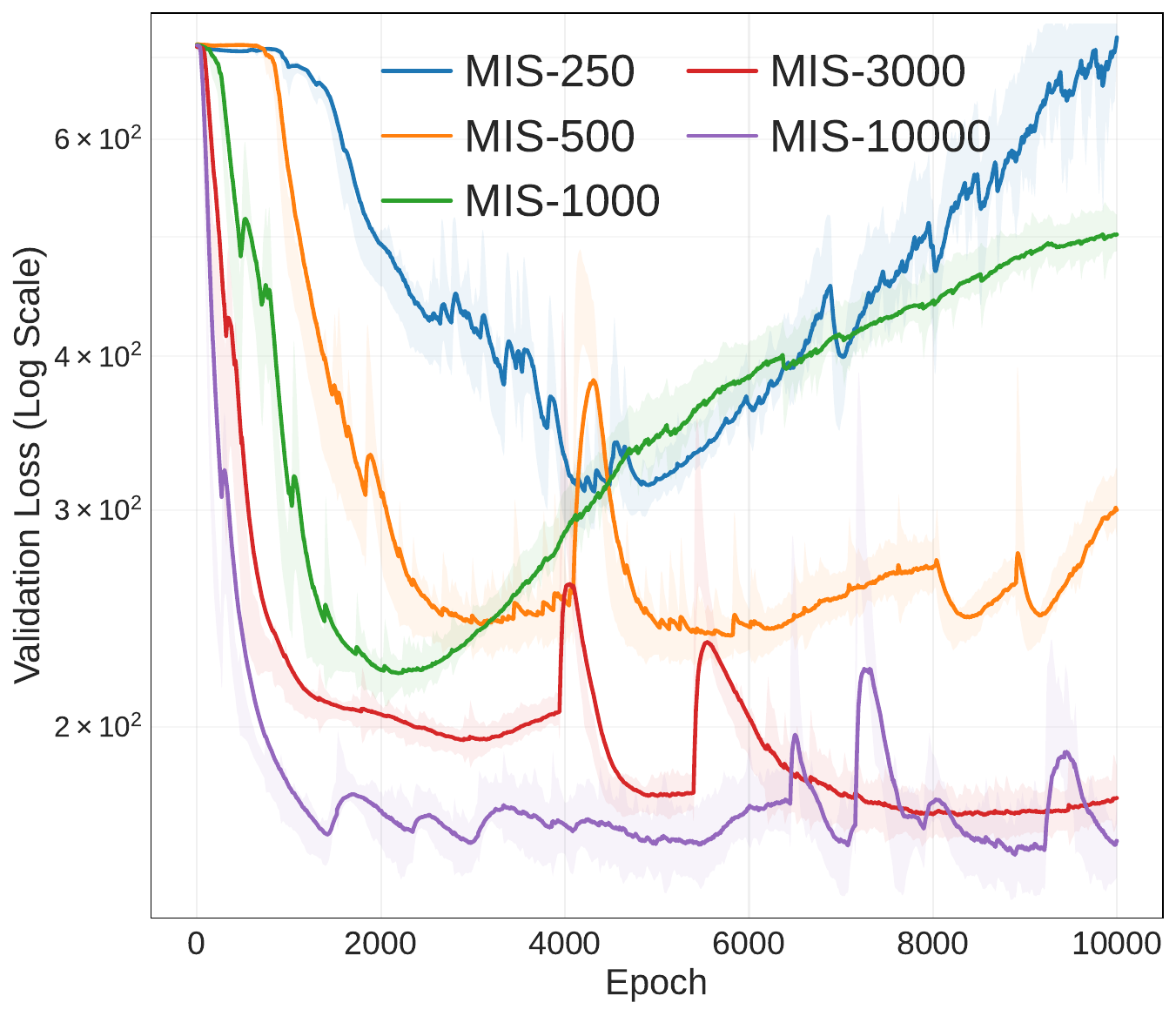}
    \end{minipage}
    \hfill
    \begin{minipage}{0.48\linewidth}
        \centering
        \includegraphics[width=\textwidth]{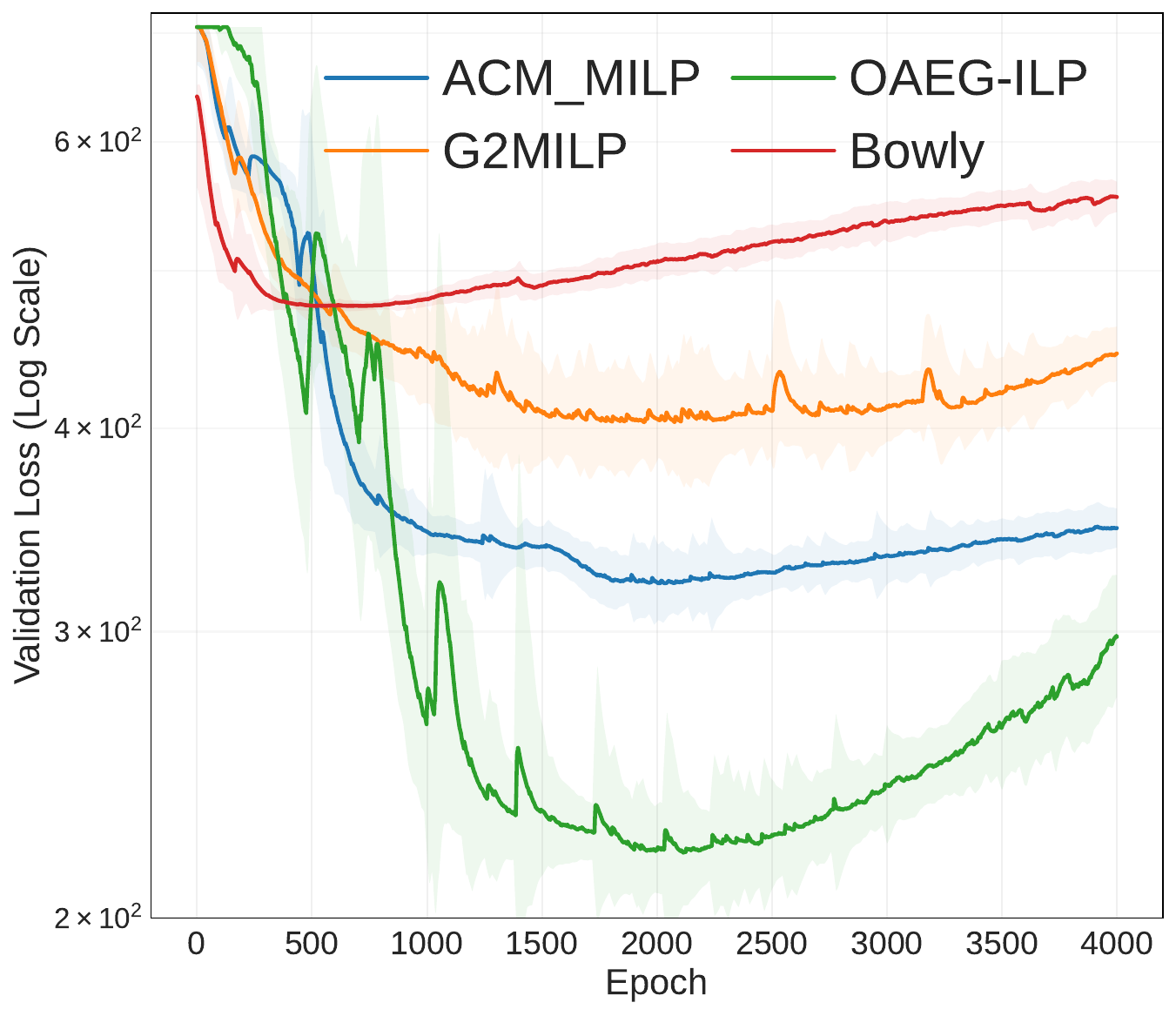}
    \end{minipage}
    \caption{Validation loss on different data scales and baselines.}
    \label{fig:valid_loss}

\end{figure}

\begin{table}
\centering
\caption{Comparison of baseline and OAEG-ILP performance across augmented datasets. ``Gen. Time/\#Inst." denotes per-instance time during the online synthesis phase, reported as the sum of data generation and label acquisition times.}
\label{exp.3.2}
\begin{tabular}{ccccc}
\hline
Model
& \#Instances
& Opt. Rate
& Gain
& Gen. Time/\#Inst.
\\
\hline

Target data
& 250
& $94.8\%$
& --
& --
\\
\hline

\multirow{2}{*}{Bowly}
& $(250+250)$
& $64.8\%$
& $-0.42$
& \multirow{2}{*}{$1.2+7200$s}
\\
& $(250+750)$
& $53.6\%$
& $-0.47$
&
\\
\hline

\multirow{2}{*}{G2MILP}
& $(250+250)$
& $94.8\%$
& $-0.37$
& \multirow{2}{*}{$25.5+6544$s}
\\
& $(250+750)$
& $95.8\%$
& $0.17$
&
\\
\hline

\multirow{2}{*}{ACM-MILP}
& $(250+250)$
& $95.1\%$
& $0.06$
& \multirow{2}{*}{$36.1+2967$s}
\\
& $(250+750)$
& $96.6\%$
& $0.34$
&
\\
\hline

\multirow{2}{*}{OAEG-ILP}
& $(250+250)$
& $97.2\%$
& $0.96$
& \multirow{2}{*}{$\mathbf{17.7}$s}
\\
& $(250+750)$
& $\mathbf{97.4\%}$
& $\mathbf{1.00}$
&
\\
\hline
\end{tabular}
\end{table}


We validate OAEG-ILP by demonstrating both the necessity of data scale and the practical benefits of the data we generate. First, Fig.~\ref{fig:valid_loss} (left) confirms the importance of scale. Models trained on small datasets exhibit significant overfitting, whereas larger datasets lead to lower, more stable validation losses and better generalization. This confirms that large-scale datasets generated by OAEG-ILP are crucial for training robust models, even if their labels are not perfectly optimal.

We then train the model using datasets augmented by different generators. Fig.~\ref{fig:valid_loss} (right) compares their validation losses during training, where the model trained with OAEG-ILP data achieves the lowest loss and exhibits better generalization. For downstream evaluation, each trained model is integrated into the same trust-region-based solver. Fig.~\ref{fig:milp_visualization} (right) further reports the average primal-bound gap over solving time on the common test set. The OAEG-ILP model reduces the gap more rapidly and reaches the smallest final gap. The corresponding numerical results are summarized in Table~\ref{exp.3.2}. It shows that the model augmented by our generated data achieves a $97.4\%$ optimality rate and a normalized objective-value gain (Gain) of $1.00$ (a Gain of $0$ indicates no improvement over the target-data-only model; positive and negative values indicate improvement and deterioration, respectively).
\begin{figure}
    \centering
    \includegraphics[width=1\linewidth]{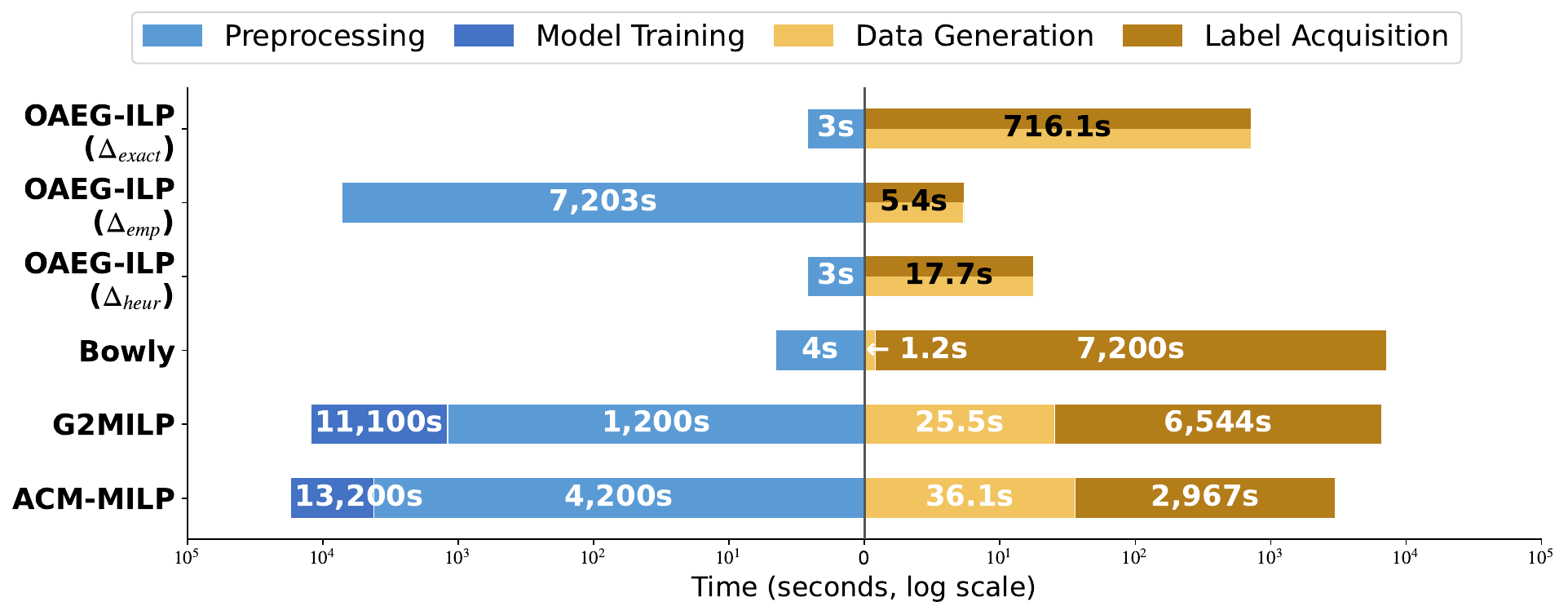}
    \caption{Comparative execution times of instance generation methods across different phases.}
    \label{fig:time_compare}
\end{figure}
\begin{figure}
\centering
\begin{minipage}[t]{0.48\linewidth}
    \includegraphics[width=1\linewidth]{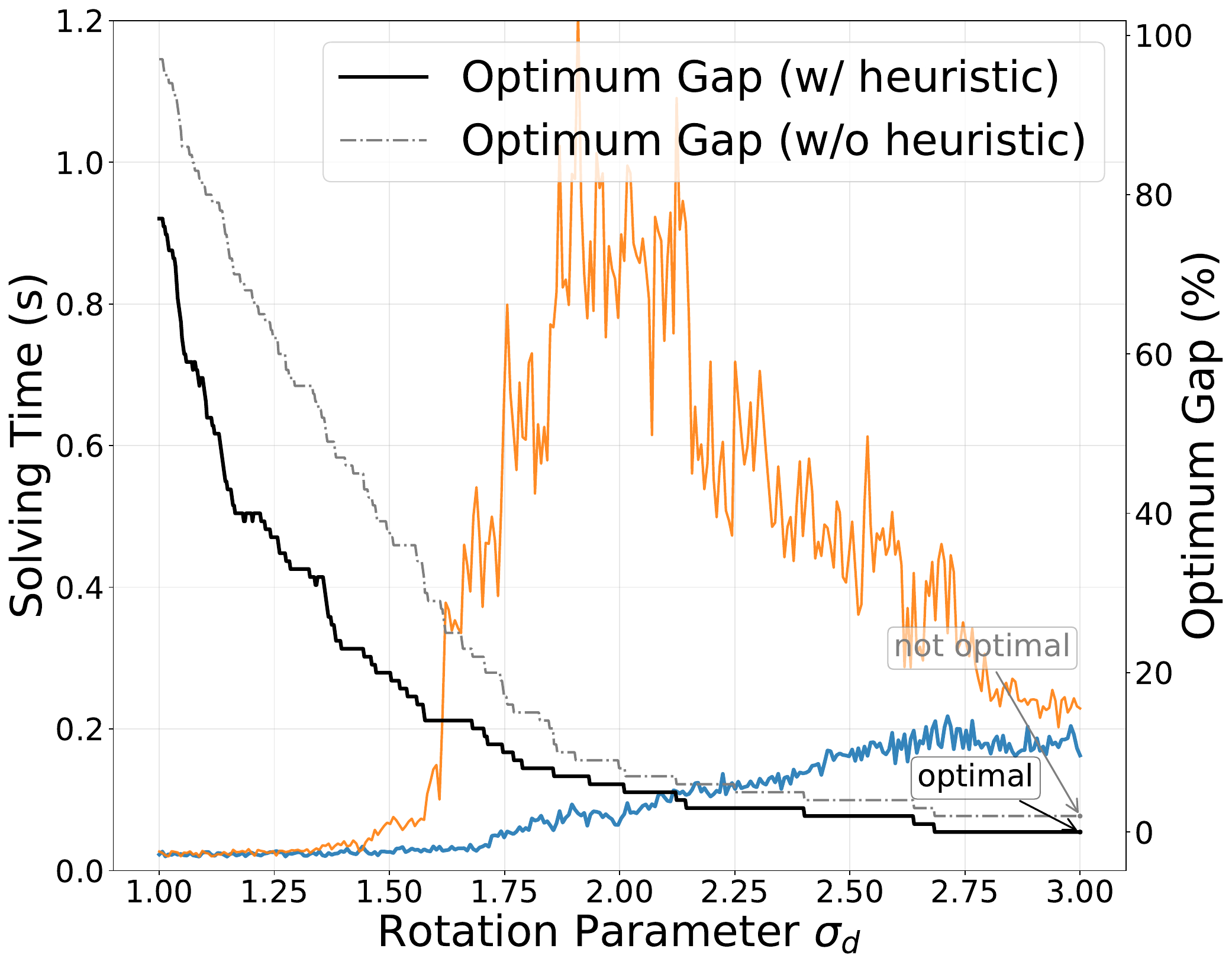}
\end{minipage}
\begin{minipage}[t]{0.48\linewidth}
\centering
    \includegraphics[width=1\linewidth]{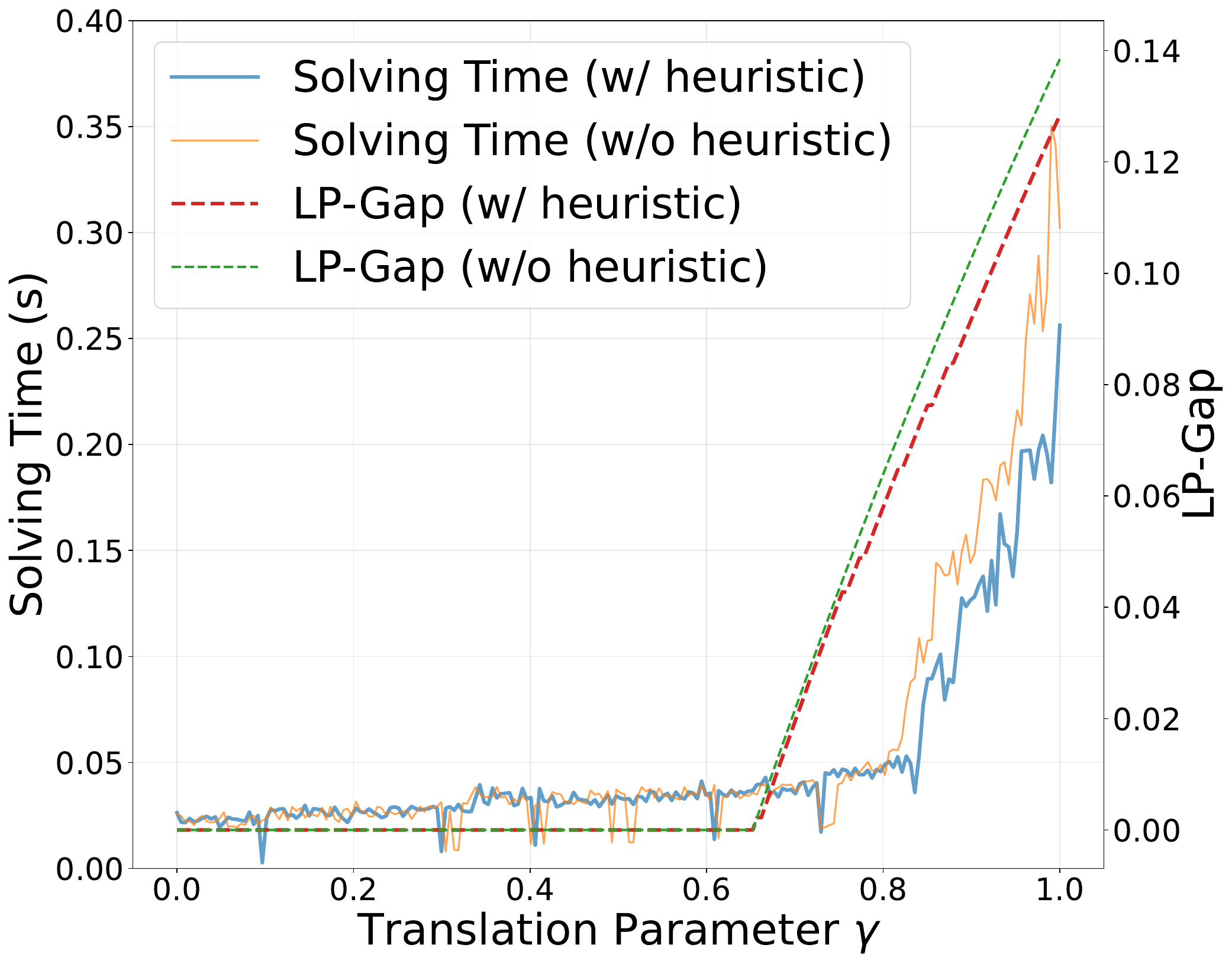}
\end{minipage}
\caption{Effect of rotation and translation on solving time, LP gap, and optimum gap. Optimum gap is the objective-value gap between the anchored label and the optimum of the generated instance at each parameter setting.}
\label{fig:effect of R}
\end{figure}

\subsubsection{Generation Efficiency}
Following the phase-wise decomposition introduced in Table \ref{tab:complexity}(b), we compare the wall-clock costs of offline preparation and online synthesis for the augmented datasets used in the preceding downstream experiment.
For the OAEG-ILP data in this comparison, we use heuristic translation with a masked-pool ratio of $\rho=0.4$. The translation scale is fixed at $\gamma_{\rm heur}=1$, which is the maximum value in its prescribed range.
This setting incurs no offline calibration, and the candidate labels are used directly in training without per-instance solver verification.
As shown in Table~\ref{exp.3.2} and Fig.~\ref{fig:time_compare}, OAEG-ILP jointly generates an instance and candidate labels in only $17.7\,\mathrm{s}$. In contrast, ML-based baselines incur offline model-training costs, and all ``generate-then-solve'' workflows require additional solver calls for label acquisition, which take over 150 times longer per instance than OAEG-ILP under the heuristic and empirical settings.

Fig.~\ref{fig:time_compare} also compares the costs of the three translation modes. Empirical translation requires offline calibration to select $\gamma_{\rm emp}$ for a desired OPR, for which we set a time limit of $7,200\,s$. Once calibrated, it subsequently generates instances and candidate labels without per-instance verification. Exact translation requires computing the safe bound $\gamma_{\rm max}$ for each instance to guarantee label optimality. Separately, Fig.~\ref{fig:timeandacc} compares the generation time across different instance sizes.
This order-of-magnitude acceleration alleviates the primary bottleneck for large-scale dataset synthesis, providing a scalable foundation for training data-hungry ML models.

\begin{figure}
    \centering
    \includegraphics[width=0.97\linewidth]{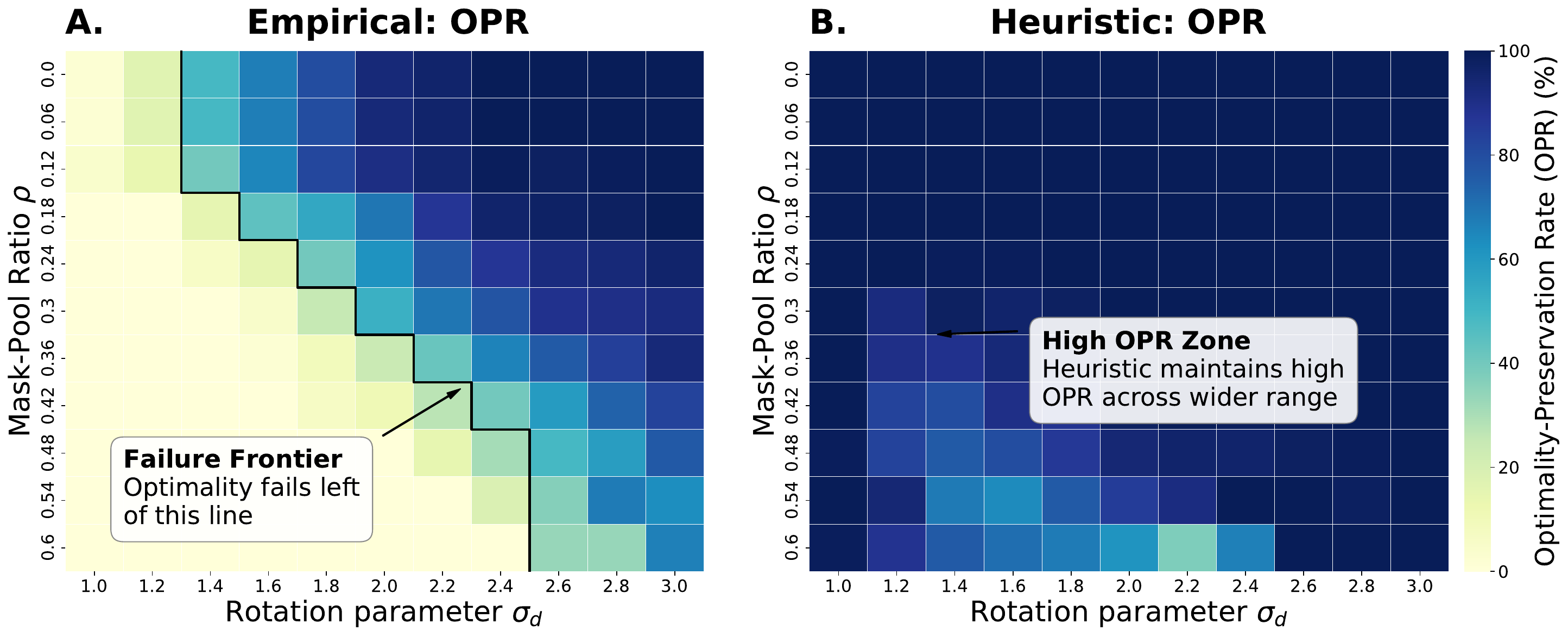}
    \caption{Enhancement of OPR via heuristic translation.}
    \label{fig:optimality preservation via heuristic}
\end{figure}

\begin{figure}
    \centering
    \includegraphics[width=0.97\linewidth]{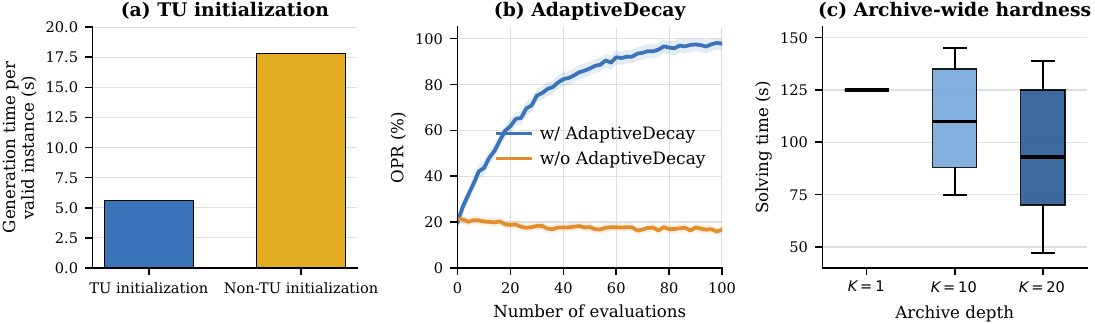}
    \caption{Ablation of key components in OAEG-ILP.}
    \label{fig:evolution_ablation}
\end{figure}

\begingroup
\subsection{Ablation Study}\label{sec:ablation}
We conduct ablation studies on MIS to isolate the effects of the principal generation and evolutionary mechanisms.

\paragraph{Rotation and Translation}
We vary rotation and translation separately while holding the other parameter fixed.
As shown in Fig.~\ref{fig:effect of R}, rotation enriches the constraint structure, making the generated instances more complex and the anchored label more robust to subsequent perturbation.
 Meanwhile, stronger translation can widen the LP gap and increase solving difficulty, but may compromise the label optimality.

\paragraph{Heuristic translation}
We replace empirical translation with heuristic translation. As shown in Fig.~\ref{fig:effect of R} and Fig.~\ref{fig:optimality preservation via heuristic}, heuristic translation achieves higher OPR over a broader parameter range while exhibiting similar trends in solving time and LP gap. It therefore expands the parameter region where instances can be generated with reliable candidate labels.

\paragraph{Initialization and evolutionary mechanisms}
Fig.~\ref{fig:evolution_ablation} evaluates three components of OAEG-ILP. TU initialization reduces the time required to obtain valid instances with anchored labels, while \texttt{AdaptiveDecay}() improves OPR during evolution. The deep-archive mechanism further enhances archive-wide diversity in instance difficulty.
\par
\endgroup

\section{Limitations and Scope}\label{sec: limit}

Despite its effectiveness, the main limitation of OAEG-ILP is its reliance on problem-specific operators. Although the framework is formulated for general ILPs, its rotation and translation operators are adapted to the constraint structure and variable domains of each problem class, as illustrated by the BSIP and MIS implementations. The MIPLIB results demonstrate that the framework extends beyond BSIP and MIS, but they do not eliminate the need for operator design for arbitrary combinatorial optimization problems.

OAEG-ILP is suitable for generating well-conditioned and structurally diverse ILP instances. Since the translation magnitude is restricted to preserve label optimality, it is unsuitable for ill-conditioned instances with excessively large LP gaps. Meanwhile, OAEG-ILP can reshape the constraint matrix across parameter configurations to achieve structural diversity. If an application requires a rigid data structure, the feasible design space of the rotation matrix becomes narrower, which may reduce flexibility of structural evolution.

\section{Conclusion}\label{conclu}

In this paper, we introduced OAEG-ILP, an evolutionary framework that overcomes the data bottleneck by jointly generating ILP instances and their candidate labels. Starting from a trivially solved integral polytope, OAEG-ILP applies mutation operators to evolve structurally diverse and challenging instances while accounting for label optimality. Through efficient synthesis of ILP instances and high-quality candidate labels, OAEG-ILP serves as a highly scalable data engine tailored for modern machine learning pipelines.



Future work will explore automated, domain-aware mutation operators to reduce manual design effort. We also plan to train models that estimate instance-specific translation boundaries from structural features. Together, these advances could reduce calibration costs and enable the generation of instance–label pairs for a wider range of problem classes.

\appendices

\section{proof of theorem \ref{th:rotation1}}\label{proof:rotation}
\begin{IEEEproof}
Since \eqref{PRB.TU} forms an integral polyhedron, its optimal solution $\bm{x}^*$ is inherently an integer vector. To prove that $\bm{x}^*$ is optimal for the rotated ILP problem \eqref{PRB.Rotation-ILP}, it suffices to show that it optimally solves its continuous LP relaxation. Thus, the remainder of this proof proceeds by verifying the standard continuous LP optimality conditions. 

($\Leftarrow$): To prove $\bm{x}^*$ is optimal for the rotated problem, we verify primal feasibility, dual feasibility, and complementary slackness for \eqref{PRB.Rotation-ILP}. 

Primal feasibility holds because 
\(
(\bm{A}+\bm{R})\bm{x}^*=\bm{A}\bm{x}^*+\bm{R}\bm{x}^*\le \bm{b}+\bm{R}\bm{x}^*.
\)
By assumption, $\tilde y_i=0$ for every
$i\in\mathcal I_{\rm inact}$. So the condition in \eqref{eq:dual-feas} implies the full dual feasibility condition $(\bm{A}+\bm{R})^\top \tilde{\bm{y}}= \bm{c}$.

The complementary slackness condition for \eqref{PRB.Rotation-ILP} at $(\bm{x}^*, \tilde{\bm{y}})$ is $\tilde{\bm{y}}^\top ((\bm{b}+\bm{R}\bm{x}^*) - (\bm{A}+\bm{R})\bm{x}^*) = 0$. This simplifies to $\tilde{\bm{y}}^\top (\bm{b}-\bm{A}\bm{x}^*)=0$, which is precisely the original complementary slackness condition and is satisfied. Since primal feasibility, dual feasibility, and complementary slackness all hold, $\bm{x}^*$ is optimal for \eqref{PRB.Rotation-ILP}.

($\Rightarrow$): Assume $\bm{x}^*$ is optimal for \eqref{PRB.Rotation-ILP}. By strong duality, there exists a dual optimal solution $\tilde{\bm{y}}\ge \bm{0}$ satisfying $(\bm{A}+\bm{R})^\top \tilde{\bm{y}}= \bm{c}$ and complementary slackness. The complementary slackness condition for \eqref{PRB.Rotation-ILP} is
$$\tilde{\bm{y}}^\top ((\bm{b}+\bm{R}\bm{x}^*) - (\bm{A}+\bm{R})\bm{x}^*) = 0,$$
which again simplifies to $\tilde{\bm{y}}^\top (\bm{b}-\bm{A}\bm{x}^*)=0$. Since for every inactive constraint $i \in \mathcal{I}_{\rm inact}$, the slack $(\bm{b}-\bm{A}\bm{x}^*)_i$ is strictly positive, it must be that $\tilde{\bm{y}}_i=0$. With the dual variables for inactive constraints being zero, the general dual feasibility condition $(\bm{A}+\bm{R})^\top \tilde{\bm{y}}= \bm{c}$ reduces to considering only the active constraints, which is exactly the condition in \eqref{eq:dual-feas}.
\end{IEEEproof}

\section{Proof of Theorem \ref{thm:representational_capacity}}\label{proof:completeness}
\begin{IEEEproof}
Given a target instance
$M^{\rm tar}=(\bm A^{\rm tar},\bm b^{\rm tar},\bm c)$
with optimal solution $\bm x^*$, we first construct a TU matrix
$\bm A_{\rm TU}$ such that
$\bm A_{\rm TU}^{\top}\bm y^{\rm TU}=\bm c$
for some $\bm y^{\rm TU}\geq\bm 0$, and set
$\bm b_{\rm init}=\bm A_{\rm TU}\bm x^*$.
Then $\bm x^*$ is primal feasible and satisfies
$\bm c^\top\bm x^*
=(\bm y^{\rm TU})^\top\bm b_{\rm init}$,
so it is optimal for the TU ancestor. Moreover, all ancestor
constraints are active at $\bm x^*$.

We explicitly construct the rotation and translation parameters as
$\bm R=\bm A^{\rm tar}-\bm A_{\rm TU}$ and
$\bm\Delta=\bm b^{\rm tar}-\bm A^{\rm tar}\bm x^*$.
Since $\bm x^*$ is feasible for $M^{\rm tar}$,
$\bm A^{\rm tar}\bm x^*\leq\bm b^{\rm tar}$, and hence
$\bm\Delta\geq\bm0$.

The generated instance exactly reconstructs $M^{\rm tar}$ because
$\bm A^{\rm gen}=\bm A_{\rm TU}+\bm R=\bm A^{\rm tar}$ and
$\bm b^{\rm gen}
=\bm A_{\rm TU}\bm x^*+\bm R\bm x^*+\bm\Delta
=\bm A^{\rm tar}\bm x^*+\bm\Delta
=\bm b^{\rm tar}$.

It remains to verify that $\bm R$ satisfies
Theorem~\ref{th:rotation1}. Since the LP relaxation of
$M^{\rm tar}$ is feasible and bounded, LP duality guarantees the
existence of $\tilde{\bm y}\geq\bm0$ such that
$(\bm A^{\rm tar})^\top\tilde{\bm y}=\bm c$.
Because all ancestor constraints are active at $\bm x^*$ and
$\bm A^{\rm tar}=\bm A_{\rm TU}+\bm R$, we obtain
$(\bm A_{\rm TU}+\bm R)^\top\tilde{\bm y}=\bm c$,
which is exactly the condition in~\eqref{eq:dual-feas}.
Therefore, $\bm R$ preserves the anchored optimum, while
$\bm\Delta$ exactly recovers the target RHS, establishing the representational capacity of the framework.
\end{IEEEproof}

\bibliographystyle{IEEEtran}
\bibliography{ref}

@article{bowly_generation_2020,
	title = {Generation techniques for linear programming instances with controllable properties},
	volume = {12},
	issn = {1867-2957},
	doi = {10.1007/s12532-019-00170-6},
	number = {3},
	journal = {Math. Program. Comput.},
	author = {Bowly, Simon and Smith-Miles, Kate and Baatar, Davaatseren and Mittelmann, Hans},
	month = sep,
	year = {2020},
	pages = {389--415},
}

@inproceedings{
geng2023a,
title={A Deep Instance Generative Framework for {MILP} Solvers Under Limited Data Availability},
author={Zijie Geng and Xijun Li and Jie Wang and Xiao Li and Yongdong Zhang and Feng Wu},
booktitle={37th Annu. Conf. Neural Inf. Process. Syst.},
year={2023},
}

@InProceedings{acm,
  title = 	 {{ACM}-{MILP}: Adaptive Constraint Modification via Grouping and Selection for Hardness-Preserving {MILP} Instance Generation},
  author =       {Guo, Ziao and Li, Yang and Liu, Chang and Ouyang, Wenli and Yan, Junchi},
  booktitle = 	 {41st Int. Conf. Mach. Learn.},
  pages = 	 {16869--16890},
  year = 	 {2024},
  volume = 	 {235},
  month = 	 {21--27 Jul},
  publisher =    {PMLR},
}

@inproceedings{
liu2024milpstudio,
title={{MILP}-StuDio: {MILP} Instance Generation via Block Structure Decomposition},
author={Haoyang Liu and Jie Wang and Wanbo Zhang and Zijie Geng and Yufei Kuang and Xijun Li and Bin Li and Yongdong Zhang and Feng Wu},
booktitle={38th Annu. Conf. Neural Inf. Process. Syst.},
year={2024},
}

@article{li_generating_2024,
	title = {Generating linear programming instances with controllable rank and condition number},
	volume = {162},
	issn = {0305-0548},
	doi = {https://doi.org/10.1016/j.cor.2023.106471},
	journal = {Comput. \& Oper. Res.},
	author = {Li, Anqi and Han, Congying and Guo, Tiande and Li, Bonan},
	year = {2024},
	pages = {106471},
}

@article{seymour_decomposition_1980,
	title = {Decomposition of regular matroids},
	volume = {28},
	issn = {0095-8956},
	doi = {https://doi.org/10.1016/0095-8956(80)90075-1},
	number = {3},
	journal = {J. Combin. Theory, Ser. B},
	author = {Seymour, P. D.},
	year = {1980},
	pages = {305--359},
}

@article{boolean_sat,
author = {Davis, Martin and Logemann, George and Loveland, Donald},
title = {A machine program for theorem-proving},
year = {1962},
issue_date = {July 1962},
publisher = {Association for Computing Machinery},
address = {New York, NY, USA},
volume = {5},
number = {7},
issn = {0001-0782},
doi = {10.1145/368273.368557},
journal = {Commun. ACM},
month = jul,
pages = {394–397},
numpages = {4}
}

@incollection{karp1972reducibility,
  title={Reducibility among combinatorial problems},
  author={Karp, Richard M},
  booktitle={50 Years of Integer Programming 1958-2008: from the Early Years to the State-of-the-Art},
  pages={219--241},
  year={2009},
  publisher={Springer}
}

@book{nemhauser1999integer,
  title={Integer and Combinatorial Optimization},
  author={Nemhauser, George and Wolsey, Laurence},
  year={1988},
  publisher={John Wiley \& Sons, Ltd}
}

@incollection{land1960automatic,
	address = {Berlin, Heidelberg},
	title = {An {Automatic} {Method} for {Solving} {Discrete} {Programming} {Problems}},
	isbn = {978-3-540-68279-0},
	booktitle = {50 {Years} of {Integer} {Programming} 1958-2008},
	publisher = {Springer Berlin Heidelberg},
	author = {Land, Ailsa H. and Doig, Alison G.},
	year = {2010},
	doi = {10.1007/978-3-540-68279-0_5},
	pages = {105--132},
}

@incollection{gomory1958outline,
	address = {Berlin, Heidelberg},
	title = {Outline of an {Algorithm} for {Integer} {Solutions} to {Linear} {Programs} and {An} {Algorithm} for the {Mixed} {Integer} {Problem}},
	isbn = {978-3-540-68279-0},
	booktitle = {50 {Years} of {Integer} {Programming} 1958-2008},
	publisher = {Springer Berlin Heidelberg},
	author = {Gomory, Ralph E.},
	year = {2010},
	doi = {10.1007/978-3-540-68279-0_4},
	pages = {77--103},
}

@article{bengio2021machine,
	title = {Machine learning for combinatorial optimization: {A} methodological tour d’horizon},
	volume = {290},
	issn = {0377-2217},
	doi = {https://doi.org/10.1016/j.ejor.2020.07.063},
	number = {2},
	journal = {Eur. J. Oper. Res.},
	author = {Bengio, Yoshua and Lodi, Andrea and Prouvost, Antoine},
	year = {2021},
	pages = {405--421},
}

@ARTICLE{lightevoopt,
  author={Ye, Huigen and Xu, Hua and Coello, Carlos A. Coello},
  journal={IEEE Trans. Evol. Comput.}, 
  title={Light-EvoOPT: A Lightweight Evolutionary Optimization Framework for Ultra-Large-Scale Mixed Integer Linear Programs}, 
  year={2025},
  volume={},
  number={},
  pages={1-1},
  doi={10.1109/TEVC.2025.3550668}}

@inproceedings{
han2023a,
title={A {GNN}-Guided Predict-and-Search Framework for Mixed-Integer Linear Programming},
author={Qingyu Han and Linxin Yang and Qian Chen and Xiang Zhou and Dong Zhang and Akang Wang and Ruoyu Sun and Xiaodong Luo},
booktitle={11th Int. Conf. Learn. Representations },
year={2023}
}

@article{reinelt1991tsplib,
author = {Reinelt, Gerhard},
title = {TSPLIB—A Traveling Salesman Problem Library},
journal = {ORSA J. Comput.},
volume = {3},
number = {4},
pages = {376-384},
year = {1991},
doi = {10.1287/ijoc.3.4.376},
eprint = {https://doi.org/10.1287/ijoc.3.4.376}
}

@article{balaset1998set,
author = {Balas, Egon and Carrera, Maria C.},
title = {A Dynamic Subgradient-Based Branch-and-Bound Procedure for Set Covering},
journal = {Oper. Res.},
volume = {44},
number = {6},
pages = {875-890},
year = {1996},
doi = {10.1287/opre.44.6.875},
eprint = {https://doi.org/10.1287/opre.44.6.875}
,
}

@book{linear_program,
author = {Bazaraa, Mokhtar S. and Jarvis, John J. and Sherali, Hanif D.},
title = {Linear programming and network flows (2nd ed.)},
year = {1990},
isbn = {0471636819},
publisher = {John Wiley \& Sons, Inc.},
address = {USA}
}

@inproceedings{Gasse19,
  title={Exact Combinatorial Optimization with Graph Convolutional Neural Networks},
  author={Gasse, Maxime and Chételat, Didier and Ferroni, Nicola and Charlin, Laurent and Lodi, Andrea},
  booktitle={32th Annu. Conf. Neural Inf. Process. Syst.},
  year={2019}
}

@misc{gurobi,
  author = {{Gurobi Optimization, LLC}},
  title = {{Gurobi Optimizer Reference Manual}},
  year = 2024,
}

@misc{mouret2015Q-D,
      title={Illuminating search spaces by mapping elites}, 
      author={Jean-Baptiste Mouret and Jeff Clune},
      year={2015},
      eprint={1504.04909},
      archivePrefix={arXiv},
      primaryClass={cs.AI},
}

@article{MIPLIB,
  author= {Gleixner, Ambros and Hendel, Gregor and Gamrath, Gerald and Achterberg, Tobias and Bastubbe, Michael and Berthold, Timo and Christophel, Philipp M. and Jarck, Kati and Koch, Thorsten and Linderoth, Jeff and L\"ubbecke, Marco and Mittelmann, Hans D. and Ozyurt, Derya and Ralphs, Ted K. and Salvagnin, Domenico and Shinano, Yuji},
  title= {{MIPLIB 2017: Data-Driven Compilation of the 6th Mixed-Integer Programming Library}},
  journal= {Math. Program. Comput.},
  year= {2021},
  doi= {10.1007/s12532-020-00194-3},
}

@article{liu2025apollo,
  title={Apollo-MILP: An alternating prediction-correction neural solving framework for mixed-integer linear programming},
  author={Liu, Haoyang and Wang, Jie and Geng, Zijie and Li, Xijun and Zong, Yuxuan and Zhu, Fangzhou and Hao, Jianye and Wu, Feng},
  journal={arXiv preprint arXiv:2503.01129},
  year={2025}
}

@article{achterberg2009scip,
  title={SCIP: solving constraint integer programs},
  author={Achterberg, Tobias},
  journal={Math. Program. Comput.},
  volume={1},
  number={1},
  pages={1--41},
  year={2009},
  publisher={Springer}
}

@incollection{achterberg_mixed_2013,
	address = {Berlin, Heidelberg},
	title = {Mixed {Integer} {Programming}: {Analyzing} 12 {Years} of {Progress}},
	isbn = {978-3-642-38189-8},
	booktitle = {Facets of {Combinatorial} {Optimization}: {Festschrift} for {Martin} {Grötschel}},
	publisher = {Springer Berlin Heidelberg},
	author = {Achterberg, Tobias and Wunderling, Roland},
	year = {2013},
	doi = {10.1007/978-3-642-38189-8_18},
	pages = {449--481},
}

@article{pugh2016quality,
  title={Quality diversity: A new frontier for evolutionary computation},
  author={Pugh, Justin K and Soros, Lisa B and Stanley, Kenneth O},
  journal={Front. Robot. AI},
  volume={3},
  pages={40},
  year={2016},
  publisher={Frontiers Media SA}
}

@article{kingma2013auto,
  title={Auto-encoding variational bayes},
  author={Kingma, Diederik P and Welling, Max},
  journal={arXiv preprint arXiv:1312.6114},
  year={2013}
}

@inproceedings{
geisler2022generalization,
title={Generalization of Neural Combinatorial Solvers Through the Lens of Adversarial Robustness},
author={Simon Geisler and Johanna Sommer and Jan Schuchardt and Aleksandar Bojchevski and Stephan G{\"u}nnemann},
booktitle={10th Int. Conf. Learn. Representations},
year={2022},
}

@article{SMITHMILES2015102,
title = {Generating new test instances by evolving in instance space},
journal = {Comput. \& Oper. Res.},
volume = {63},
pages = {102-113},
year = {2015},
issn = {0305-0548},
doi = {https://doi.org/10.1016/j.cor.2015.04.022},
author = {Kate Smith-Miles and Simon Bowly},
}

@incollection{vanderbeck:BSIP,
  TITLE = {{Reformulation and Decomposition of Integer Programs}},
  AUTHOR = {Vanderbeck, Fran{\c c}ois and Wolsey, Laurence},
  TYPE = {Research Report},
  BOOKTITLE = {{50 Years of Integer Programming 1958-2008}},
  HAL_LOCAL_REFERENCE = {CORE DP 2009/16},
  EDITOR = {J{\"u}nger and M. and Liebling and Th.M. and Naddef and D. and Nemhauser and G.L. and Pulleyblank and W.R. and Reinelt and G. and Rinaldi and G. and Wolsey and L.A.},
  PUBLISHER = {{Springer}},
  YEAR = {2010},
  DOI = {10.1007/978-3-540-68279-0\_13},
  HAL_ID = {inria-00392254},
  HAL_VERSION = {v1},
}

\par\medskip
\noindent\textit{Note: This manuscript was submitted to IEEE
Transactions on Evolutionary Computation (TEVC) and was
rejected after 4 rounds of peer review.}
\end{document}